\pdfoutput=1
\documentclass{article} %
\makeatletter

\usepackage{eso-pic} %
\RequirePackage{fancyhdr}
\RequirePackage{natbib}

\setcitestyle{authoryear,round,citesep={;},aysep={,},yysep={;}}

\newif\ificlrfinal
\iclrfinalfalse
\def\iclrfinalcopy{\iclrfinaltrue}

\def\addcontentsline#1#2#3{}

\def\maketitle{\par
\begingroup
   \def\thefootnote{\fnsymbol{footnote}}
   \def\@makefnmark{\hbox to 0pt{$^{\@thefnmark}$\hss}} %
   \long\def\@makefntext##1{\parindent 1em\noindent
                            \hbox to1.8em{\hss $\m@th ^{\@thefnmark}$}##1}
   \@maketitle \@thanks
\endgroup
\setcounter{footnote}{0}
\let\maketitle\relax \let\@maketitle\relax
\gdef\@thanks{}\gdef\@author{}\gdef\@title{}\let\thanks\relax}

\usepackage{fancyhdr}
\def\@maketitle{\vbox{\hsize\textwidth
{\LARGE\sc \@title\par}
\ificlrfinal

    \def\And{\end{tabular}\hfil\linebreak[0]\hfil
            \begin{tabular}[t]{l}\bf\rule{\z@}{24pt}\ignorespaces}%
  \def\AND{\end{tabular}\hfil\linebreak[4]\hfil
            \begin{tabular}[t]{l}\bf\rule{\z@}{24pt}\ignorespaces}%
    \begin{tabular}[t]{l}\bf\rule{\z@}{24pt}\@author\end{tabular}%
\fi
\vskip 0.3in minus 0.1in}}

\renewenvironment{abstract}{\vskip.075in\centerline{\large\sc
Abstract}\vspace{0.5ex}\begin{quote}}{\par\end{quote}\vskip 1ex}

\def\section{\@startsection {section}{1}{\z@}{-2.0ex plus
    -0.5ex minus -.2ex}{1.5ex plus 0.3ex
minus0.2ex}{\large\sc\raggedright}}

\def\subsection{\@startsection{subsection}{2}{\z@}{-1.8ex plus
-0.5ex minus -.2ex}{0.8ex plus .2ex}{\normalsize\sc\raggedright}}
\def\subsubsection{\@startsection{subsubsection}{3}{\z@}{-1.5ex
plus      -0.5ex minus -.2ex}{0.5ex plus
.2ex}{\normalsize\sc\raggedright}}
\def\paragraph{\@startsection{paragraph}{4}{\z@}{1.5ex plus
0.5ex minus .2ex}{-1em}{\normalsize\bf}}
\def\subparagraph{\@startsection{subparagraph}{5}{\z@}{1.5ex plus
  0.5ex minus .2ex}{-1em}{\normalsize\sc}}

\skip\footins 9pt plus 4pt minus 2pt
\def\footnoterule{\kern-3pt \hrule width 12pc \kern 2.6pt }
\leftmargini\leftmargin \leftmarginii 2em
\def\@listi{\leftmargin\leftmargini}
\def\@listii{\leftmargin\leftmarginii
   \labelwidth\leftmarginii\advance\labelwidth-\labelsep
   \topsep 2pt plus 1pt minus 0.5pt
   \parsep 1pt plus 0.5pt minus 0.5pt
   \itemsep \parsep}
\def\@listiii{\leftmargin\leftmarginiii
    \labelwidth\leftmarginiii\advance\labelwidth-\labelsep
    \topsep 1pt plus 0.5pt minus 0.5pt
    \parsep \z@ \partopsep 0.5pt plus 0pt minus 0.5pt
    \itemsep \topsep}
\def\@listiv{\leftmargin\leftmarginiv
     \labelwidth\leftmarginiv\advance\labelwidth-\labelsep}
\def\@listv{\leftmargin\leftmarginv
     \labelwidth\leftmarginv\advance\labelwidth-\labelsep}
\def\@listvi{\leftmargin\leftmarginvi
     \labelwidth\leftmarginvi\advance\labelwidth-\labelsep}

\belowdisplayskip \abovedisplayskip
\def\normalsize{\@setsize\normalsize{11pt}\xpt\@xpt}
\def\small{\@setsize\small{10pt}\ixpt\@ixpt}
\def\footnotesize{\@setsize\footnotesize{10pt}\ixpt\@ixpt}
\def\scriptsize{\@setsize\scriptsize{8pt}\viipt\@viipt}
\def\tiny{\@setsize\tiny{7pt}\vipt\@vipt}
\def\large{\@setsize\large{14pt}\xiipt\@xiipt}
\def\Large{\@setsize\Large{16pt}\xivpt\@xivpt}
\def\LARGE{\@setsize\LARGE{20pt}\xviipt\@xviipt}
\def\huge{\@setsize\huge{23pt}\xxpt\@xxpt}
\def\Huge{\@setsize\Huge{28pt}\xxvpt\@xxvpt}

\makeatother
\usepackage{times}

\usepackage{amsmath,amsfonts,bm}

\def\eqref#1{equation~\ref{#1}}

\def\1{\bm{1}}

\DeclareMathAlphabet{\mathsfit}{\encodingdefault}{\sfdefault}{m}{sl}
\SetMathAlphabet{\mathsfit}{bold}{\encodingdefault}{\sfdefault}{bx}{n}

\usepackage{hyperref}
\usepackage[table]{xcolor}
\definecolor{promptblue}{RGB}{47,98,158}
\definecolor{diporow}{RGB}{210,230,245}
\definecolor{codeurl}{RGB}{47,98,158}
\hypersetup{
  colorlinks=true,
  linkcolor=red,
  citecolor=[rgb]{0.20,0.45,0.28},
  urlcolor=codeurl
}
\usepackage{url}
\usepackage{booktabs}
\usepackage{multirow}
\usepackage{graphicx}
\usepackage{wrapfig}
\usepackage{float}
\usepackage{tcolorbox}
\usepackage{caption}
\usepackage{subcaption}
\title{Beyond Local Positives: LLM-Verified \\
Diverse Positive Mining for Generalized \\
Category Discovery}

\author{
Hongfan Zhao\textsuperscript{\textbf{1}}, Hongwei Du\textsuperscript{\textbf{2,3}}, Peibo Song\textsuperscript{\textbf{1,4,5}}, Zihao Wang\textsuperscript{\textbf{1,4,5}}, Geng Fu\textsuperscript{\textbf{1}},\\
\bfseries Jinshuo Zhang\textsuperscript{\textbf{1,4,5}}, Xin Kang\textsuperscript{\textbf{1}}, Xinyue Zhang\textsuperscript{\textbf{6,7,*}}, Fangxun Bao\textsuperscript{\textbf{1,*}}\\[4pt]
\parbox[t]{\dimexpr\textwidth-2\tabcolsep\relax}{\normalfont\small\raggedright
\textsuperscript{\textbf{1}}Shandong University\quad
\textsuperscript{\textbf{2}}Inspur Genersoft Co. Ltd., Inspur Group Co. Ltd.\quad
\textsuperscript{\textbf{3}}Shandong Key Lab of Automated Complex Network Software Construction\quad
\textsuperscript{\textbf{4}}Lee Kong Chian School of Medicine, Nanyang Technological University\quad
\textsuperscript{\textbf{5}}MedVisAI Lab\quad
\textsuperscript{\textbf{6}}School of Mathematics and Statistics, Qilu University of Technology (Shandong Academy of Sciences)\quad
\textsuperscript{\textbf{7}}Shandong Artificial Intelligence Institute, Qilu University of Technology (Shandong Academy of Sciences)}
}

\iclrfinalcopy
\begin{document}

\maketitle
\begingroup
\renewcommand{\thefootnote}{\fnsymbol{footnote}}
\footnotetext[1]{Corresponding authors. \quad Email: \href{mailto:202411940@mail.sdu.edu.cn}{\textcolor{black}{202411940@mail.sdu.edu.cn}}, \href{mailto:xyzhang@qlu.edu.cn}{\textcolor{black}{xyzhang@qlu.edu.cn}}, \href{mailto:fxbao@sdu.edu.cn}{\textcolor{black}{fxbao@sdu.edu.cn}}}
\endgroup

\begin{abstract}
Generalized Category Discovery (GCD) aims to recognize known categories and discover novel ones from unlabeled data given limited labeled examples of known categories. A central difficulty is constructing effective training signals for unlabeled instances, especially for novel categories. Recent LLM-assisted methods primarily improve the semantic reliability of these signals, but under-emphasize positive diversity: the coverage of same-class pairs that are less similar under the current representation. An oracle study with ground-truth filtering confirms this gap: even when all positives are same-class pairs, restricting them to highly similar candidates still limits discovery. However, expanding the candidate pool also introduces false-positive relations when ground-truth labels are unavailable. To address this trade-off, we propose \textbf{DiPo} (\textbf{Di}verse \textbf{Po}sitive mining), a budgeted two-path framework for neighborhood contrastive learning. For a fraction of anchors, DiPo expands the candidate pool and uses LLM same-or-different judgments to retain semantically valid, less-similar positives; for the remaining anchors, it uses the nearest cluster-consistent mutual neighbor as a reliable local positive. Extensive experiments show that DiPo attains the best average performance among strong LLM-assisted baselines and is particularly effective on novel-class discovery.
Code is available at \href{https://github.com/fhzzz/DiPo}{DiPo}.
\end{abstract}

\begin{figure}[H]
\centering
\begin{subfigure}[t]{0.32\textwidth}
\centering
\includegraphics[width=\linewidth]{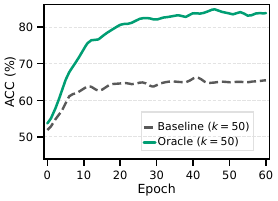}
\caption{Oracle vs.\ baseline.}
\label{fig:motivation}
\end{subfigure}%
\hfill
\begin{subfigure}[t]{0.32\textwidth}
\centering
\includegraphics[width=\linewidth]{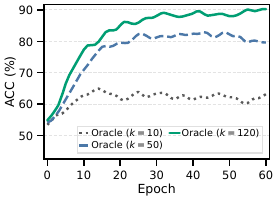}
\caption{Oracle neighborhood size.}
\label{fig:oracle-acc}
\end{subfigure}%
\hfill
\begin{subfigure}[t]{0.32\textwidth}
\centering
\includegraphics[width=\linewidth]{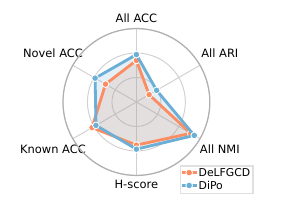}
\caption{DiPo vs.\ DeLFGCD.}
\label{fig:intro-cmp}
\end{subfigure}
\caption{\textbf{Why diverse positives matter} (BANKING, KCR$=$25\%).
(a)~Removing false-positive neighbors (oracle) improves ACC over NCL.
(b)~When all positives are constrained to be same-class, a small neighborhood ($K{=}10$) yields limited gains, whereas larger pools ($K{=}50$ and $K{=}120$) continue to improve ACC.
(c)~DiPo outperforms DeLFGCD on overall ACC/ARI/NMI, H-score, and novel-class ACC.}
\label{fig:intro}
\end{figure}

\section{Introduction}

In many real-world applications, the category space is not fixed: new user requests, discussion topics, and business categories continually emerge, while only a subset of categories can be annotated. Generalized Category Discovery (GCD)~\citep{vaze2022gcd,cao2022open-world} addresses this setting: a model must recognize known categories and discover novel ones from partially labeled data. The central difficulty is constructing training signals for unlabeled instances, especially for novel categories, for which no labeled exemplars are available~\citep{han2019learning,fini2021uno}.

A common strategy is to supplement the limited labeled data with pseudo-supervision derived from the unlabeled instances, such as contrastive relations, clustering assignments, or neighborhood structures~\citep{han2019learning,lin2020discovering,zhang2021discovering,vaze2022gcd,zhang-etal-2022-new,wen2023simgcd,caron2018deep,vangansbeke2020scan}. However, when these signals are inferred from the evolving representation, they can be unreliable. Semantically inconsistent relations may be introduced as positive supervision and repeatedly reinforced during representation refinement, causing incorrect structures to persist, particularly for novel categories. Recent GCD methods have explored large language models (LLMs)~\citep{brown2020language} as an external semantic signal to improve the reliability of this representation-derived pseudo-supervision.

\textbf{However, reliability alone does not make a supervision relation sufficient for effective discovery.} We investigate this issue through controlled oracle experiments in GCD. First, replacing representation-derived relations with ground-truth-consistent relations improves discovery performance, confirming the importance of semantic reliability (Fig.~\ref{fig:motivation}). Yet, even when all positive relations are guaranteed to be semantically correct, restricting them to a narrow neighborhood remains suboptimal: expanding the candidate neighborhood can yield further gains (Fig.~\ref{fig:oracle-acc}). These gains cannot be attributed to a difference in purity, since the oracle keeps the retained relations ground-truth consistent at every neighborhood size. Instead, broader neighborhoods expose same-class relations that are inaccessible when supervision is confined to a small neighborhood in the current representation. Thus, positive supervision in GCD faces a tension between reliability and diversity: expanding the candidate pool provides more diverse positive relations, but also introduces more potentially incorrect relations when semantic labels are unavailable.

We propose \textbf{DiPo} (\textbf{Di}verse \textbf{Po}sitive mining) to address this tension with selective LLM supervision. DiPo treats the learned neighborhood as a candidate pool rather than as the positive set. For a fraction of anchors, it expands the neighborhood so that more diverse same-class pairs enter the candidate pool, and applies LLM same-or-different judgments to that pool so those pairs can be kept as positives. For the remaining anchors, it selects the nearest cluster-consistent mutual neighbor, so the positive stays reliable without an LLM judgment. DiPo improves overall discovery and narrows the performance gap between known and novel categories on standard text GCD benchmarks. Our contributions are threefold:

\textbf{(1)} We show through a controlled oracle study that positive supervision in text GCD requires both semantic reliability and diversity: even ground-truth-consistent positives remain weak when drawn only from a narrow neighborhood.

\textbf{(2)} We propose DiPo, which decouples candidate exploration from positive selection: retrieved neighborhoods serve as candidate pools, and selective semantic verification identifies reliable positives beyond the local neighborhood.

\textbf{(3)} On BANKING, CLINC, and StackOverflow, DiPo attains the best average performance among strong LLM-assisted baselines, with larger gains on novel categories that narrow the gap between known and novel categories.

\section{Rethinking Positive Construction in GCD}
\label{sec:rethinking}

\textbf{Problem Formulation.}
Let \(\mathcal{C}=\mathcal{C}_k\cup\mathcal{C}_u\) with \(\mathcal{C}_k\cap\mathcal{C}_u=\emptyset\) and \(C=|\mathcal{C}|\), where \(\mathcal{C}_k\) and \(\mathcal{C}_u\) denote the known and novel categories.
The known category ratio (KCR) is \(|\mathcal{C}_k|/C\), the fraction of categories treated as known.
The training data consist of labeled instances \(\mathcal{D}_l=\{(x_i,y_i)\}_{i=1}^{N_l}\) with \(y_i\in\mathcal{C}_k\), and unlabeled instances \(\mathcal{D}_u=\{x_i\}_{i=1}^{N_u}\), whose labels may belong to either \(\mathcal{C}_k\) or \(\mathcal{C}_u\).
Only labels from \(\mathcal{C}_k\) are observed during training, while no class names or exemplars from \(\mathcal{C}_u\) are provided~\citep{vaze2022gcd}.
The goal is to learn an encoder \(f_\theta\) that maps each instance to an embedding \(\mathbf{z}_i=f_\theta(x_i)\) such that instances from all \(C\) categories can be grouped. At test time, the learned embeddings are clustered into \(C\) groups (Appendix~\ref{app:data-metrics}).

\subsection{Neighborhood-based Contrastive Learning}
\label{sec:ncl}
Our baseline, Neighborhood Contrastive Learning (NCL)~\citep{zhong2021ncl}, uses neighbors in the current representation as positives. Given an anchor instance \(x_i\) with L2-normalized embedding \(\mathbf z_i\), we retrieve its \(K\) nearest neighbors and denote them by
$$ \mathcal N_K(x_i)=\{x_{i,1},\ldots,x_{i,K}\}. $$
One neighbor \(x_i^+\in\mathcal N_K(x_i)\) is drawn uniformly at random and used as a positive for the anchor, in addition to same-label pairs when both instances are labeled. The anchor and this neighbor are encoded separately and used in a supervised contrastive objective~\citep{khosla2020supcon,chen2020simclr,oord2018representation,gao2021simcse}:
$$ \mathcal L_{\mathrm{SupCon}} = -\frac{1}{|\mathcal B|}\sum_{i\in\mathcal B}\frac{1}{|\mathcal P(i)|}\sum_{p\in\mathcal P(i)}\log\frac{\exp(\mathbf z_i^\top\mathbf z_p/\tau)}{\sum_{a\in\mathcal B\setminus\{i\}}\exp(\mathbf z_i^\top\mathbf z_a/\tau)}, $$
where \(\mathcal B\) is a mini-batch of encoded views, \(\mathcal P(i)\) denotes the positive views of \(i\) in \(\mathcal B\), and \(\tau\) is the temperature. For every \(K\), this draw returns one neighborhood positive. The neighborhood size \(K\) changes only the candidate set.

\subsection{Semantic Reliability of Neighborhood Relations}
\label{sec:reliability}

\begin{wrapfigure}{r}{0.51\linewidth}
\centering
\includegraphics[width=\linewidth]{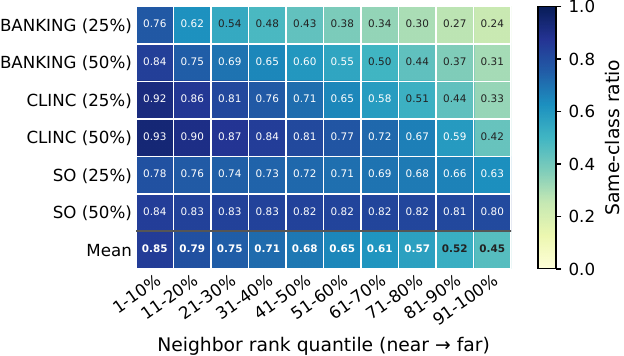}
\caption{\textbf{Neighborhood purity by rank quantile.}
Same-class neighbor ratio in successive Top-$K$ rank bins across datasets and KCR settings. Mean purity drops from $0.85$ (nearest 10\%) to $0.45$ (farthest 10\%).}
\label{fig:purity}
\end{wrapfigure}
The neighbor drawn above provides pseudo-supervision from the current representation, so its reliability depends on representation quality. In particular, the neighbor may be semantically inconsistent with the anchor when similarity does not reflect class membership, especially for novel categories without labeled exemplars.

To quantify the reliability of representation-derived neighborhoods, we measure neighborhood purity, defined as the proportion of same-class neighbors, across successive rank intervals within neighborhoods from the pretrained encoder, for BANKING, CLINC, and StackOverflow at KCR$=$25\% and $50\%$. As shown in Fig.~\ref{fig:purity}, purity falls steadily with neighbor rank in every setting, and even the nearest band still admits cross-class relations, so representation similarity is an imperfect proxy for class membership. The degradation is sharper for novel-class anchors than for known-class anchors (Appendix~\ref{app:purity-known-unknown}).

\begin{wrapfigure}{r}{0.51\linewidth}
\centering
\begin{minipage}[t]{0.48\linewidth}
\centering
\includegraphics[width=\linewidth]{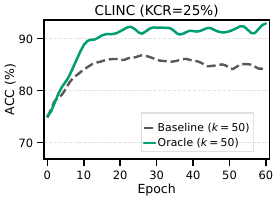}
\end{minipage}\hfill
\begin{minipage}[t]{0.48\linewidth}
\centering
\includegraphics[width=\linewidth]{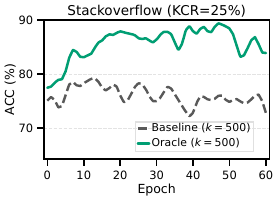}
\end{minipage}
\caption{\textbf{Oracle vs.\ baseline training dynamics.}
Removing semantically inconsistent neighbors improves ACC on CLINC (left) and StackOverflow (right).}
\label{fig:oracle-dynamics}
\end{wrapfigure}
To isolate the effect of semantic reliability, we construct an oracle variant that uses the same Top-$K$ as the baseline and retains only same-class neighbors according to the ground-truth labels. As shown in Fig.~\ref{fig:motivation} for BANKING and Fig.~\ref{fig:oracle-dynamics} for CLINC and StackOverflow, this ground-truth filtering yields a large ACC gain over that baseline. The gap shows that cross-class neighbors harm discovery, confirming that semantic reliability matters for neighborhood contrastive learning.

\subsection{Beyond a Narrow Neighborhood}
\label{sec:diversity}

A natural next question is whether any same-class neighbor is equally useful once purity is perfect, or whether neighborhood \emph{size} still matters.
We therefore keep the ground-truth filter and vary only \(K\).
As in Sec.~\ref{sec:ncl}, each anchor still contributes one neighborhood positive, so changing \(K\) changes only the candidate set from which that positive is drawn.

\begin{figure}[t]
\centering
\begin{subfigure}[t]{0.24\textwidth}
\centering
\includegraphics[width=\linewidth]{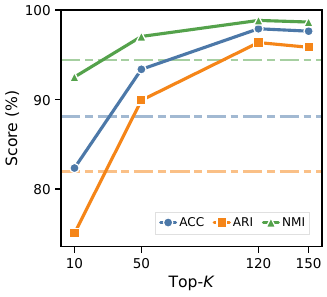}
\caption{CLINC.}
\label{fig:oracle-k-clinc}
\end{subfigure}%
\hfill
\begin{subfigure}[t]{0.24\textwidth}
\centering
\includegraphics[width=\linewidth]{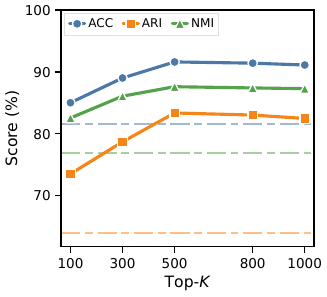}
\caption{StackOverflow.}
\label{fig:oracle-k-so}
\end{subfigure}%
\hfill
\begin{subfigure}[t]{0.24\textwidth}
\centering
\includegraphics[width=\linewidth]{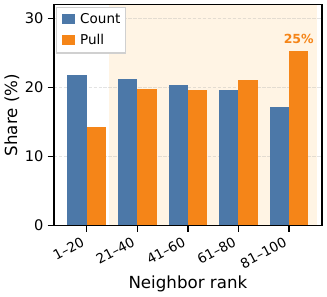}
\caption{Count vs.\ pull.}
\label{fig:pos-coverage}
\end{subfigure}%
\hfill
\begin{subfigure}[t]{0.24\textwidth}
\centering
\includegraphics[width=\linewidth]{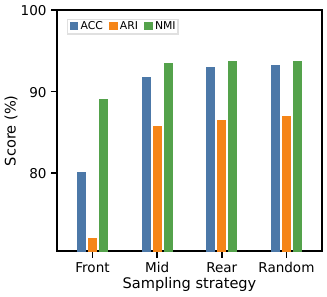}
\caption{Sampling strategy.}
\label{fig:sampling}
\end{subfigure}
\caption{\textbf{Oracle neighborhood size, pull, and sampling} (KCR$=$25\%).
(a)--(b)~Oracle ACC/ARI/NMI vs.\ Top-$K$ on CLINC and StackOverflow (dashed: NCL).
(c)~Count vs.\ InfoNCE pull by rank bin on BANKING ($K{=}100$).
(d)~Front/Mid/Rear/Random sampling of \(M\) candidates on BANKING.}
\label{fig:oracle-k}
\end{figure}

At KCR$=$25\%, oracle ACC/ARI/NMI rise with \(K\) and then level off on BANKING (Fig.~\ref{fig:oracle-acc}), CLINC (Fig.~\ref{fig:oracle-k-clinc}), and StackOverflow (Fig.~\ref{fig:oracle-k-so}).
On all three datasets, a small pool can leave the oracle below the NCL baseline: restricting same-class positives to the nearest ranks can hurt performance more than admitting the false positives that NCL allows.
Every oracle neighbor is from the same class as its anchor, so the gains from larger \(K\) are not from higher purity.
What \(K\) controls is access to same-class neighbors at larger ranks.
Under \(K{=}100\) on BANKING, selected oracle positives span many rank bins, but farther neighbors dominate the InfoNCE attractive weight (Fig.~\ref{fig:pos-coverage}).
Appendix~\ref{app:hardpos-grad} defines this weight as \emph{pull}~\citep{oord2018representation}: ranks \(81\)--\(100\) contribute more than ranks \(1\)--\(20\), despite fewer selections.

To test where useful same-class relations lie under a fixed candidate budget \(M\), we compare Front, Mid, Rear, and Random sampling of \(M\) candidates from a fixed Top-$K$, with ground-truth filtering applied only to the sampled candidates (Fig.~\ref{fig:sampling}).
Front draws from the nearest third of Top-$K$, Mid and Rear from progressively less local thirds, and Random uniformly from the full neighborhood.
Front underperforms Mid, Rear, and Random; the latter three remain close.
The same ordering holds on CLINC and StackOverflow (Appendix~\ref{app:oracle-sampling}).
Because each strategy still contributes one neighborhood positive per anchor, the gap is not about how many relations enter training, but about where the candidates come from.

Sec.~\ref{sec:reliability} showed that false neighbors hurt; the experiments above show that even perfect same-class neighbors help more when they are not restricted to the nearest ranks.
We therefore treat the retrieved neighborhood as a \emph{candidate pool} rather than a fixed positive set, and take \emph{positive diversity} to mean drawing same-class neighbors from a wider range of ranks under the current embedding.

\section{Methodology}

\subsection{Overview}
\begin{figure*}[t]
\centering
\includegraphics[width=\linewidth]{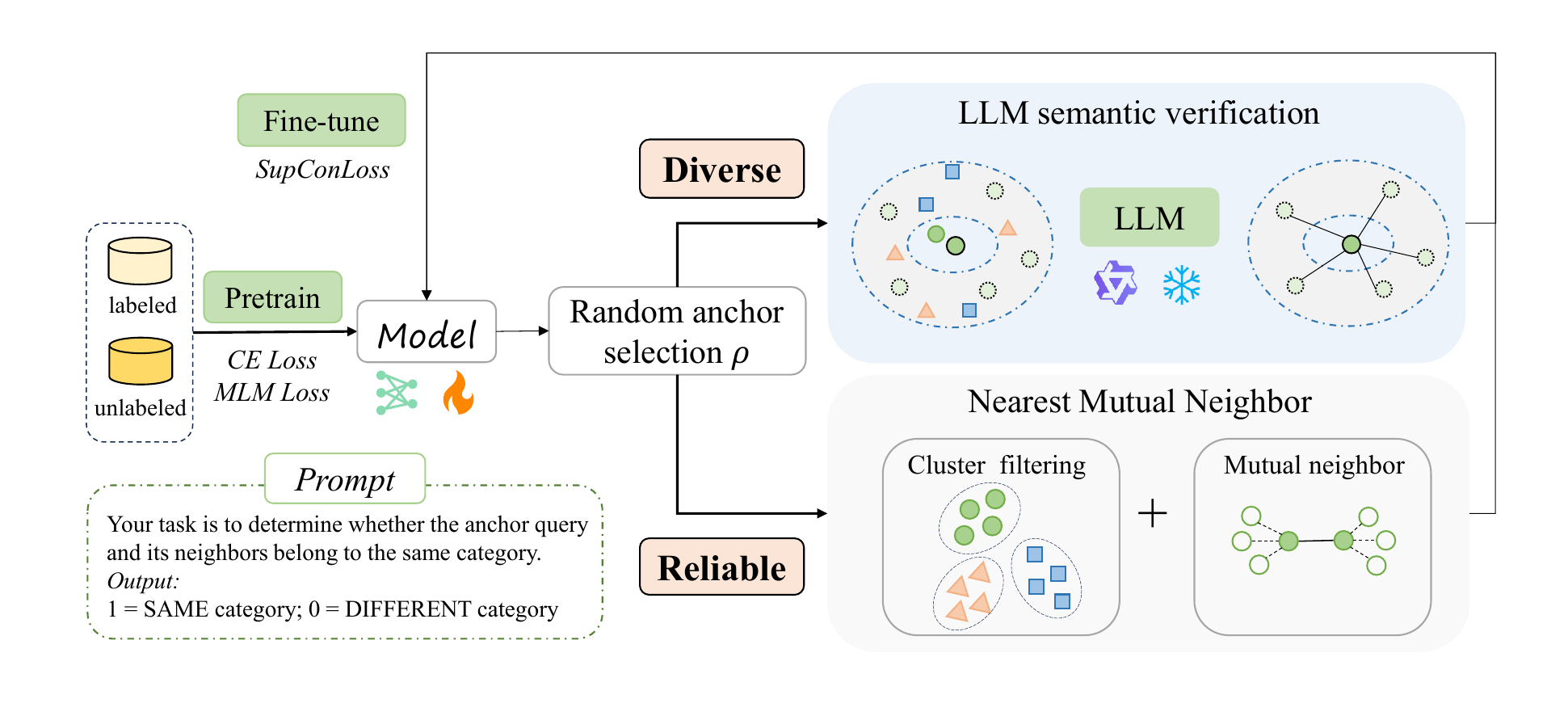}
\caption{\textbf{Overview of DiPo.}
A random fraction of anchors take the LLM path: expand the neighborhood, sample \(M\) candidates, and retain same-class relations via LLM verification.
The remaining anchors take the unqueried path: keep the nearest cluster-consistent mutual neighbor.
Both paths feed the same supervised contrastive objective.}
\label{fig:framework}
\end{figure*}

Building on Sec.~\ref{sec:rethinking}, DiPo addresses the tension between reliability and diversity by treating the retrieved neighborhood as a \emph{candidate pool} and decoupling candidate exploration from positive selection.
Under a limited LLM budget, for a random fraction \(\rho\) of anchors, DiPo verifies candidates from an expanded pool to recover reliable same-class positives beyond the local neighborhood.
The remaining anchors use the nearest cluster-consistent mutual neighbor, so positives stay reliable without an LLM judgment.
Both paths feed the same supervised contrastive objective; only the positive source changes (Fig.~\ref{fig:framework}).

\subsection{LLM-Assisted Diverse Positive Mining}
\label{sec:llm-diverse}

\textbf{Random anchor selection.}
We form the LLM-path anchor set \(\mathcal A\) by uniform sampling over the \(N=N_l+N_u\) training instances, with \(\lvert\mathcal A\rvert=\lfloor\rho N\rfloor\).
For each anchor \(x_i\in\mathcal A\), candidates are explored and verified as follows. Appendix~\ref{app:anchor-select} compares this rule with entropy-based alternatives under the same query budget.

\textbf{Expanded candidate exploration.}
The candidate pool is the \(K\)-nearest-neighbor set \(\mathcal N_K(x_i)\) defined in Sec.~\ref{sec:ncl}; a larger \(K\) extends it beyond a narrow neighborhood for semantic verification and subsequent positive construction. From this neighborhood, we sample \(M\) candidates according to a sampling policy \(\pi\):
$$
\mathcal S_i=\operatorname{Sample}_M(\mathcal N_K(x_i);\pi).
$$
Here, \(\pi\) specifies how the $M$ candidates are drawn from the ranked neighborhood for verification. By default we sample uniformly at random from the full \(\mathcal N_K(x_i)\); for ablation we also restrict sampling to the front or the rear of this ranking.

The neighborhood size \(K\) determines the breadth of candidate relations available for exploration, whereas \(M\) controls the number of candidates submitted for semantic verification. Verifying all \(K\) neighbors with the LLM is impractical. Sampling \(M\) candidates from this larger pool for verification is sufficient to achieve strong performance.

\textbf{LLM relational verification.}
We use an LLM to verify the semantic consistency between each anchor and its sampled candidates. Given an anchor \(x_i\) and candidate set \(\mathcal S_i\), we formulate the task as a binary relational judgment:
$$
g(x_i,x_j)\in\{0,1\},
$$
where \(g(x_i,x_j)=1\) indicates that the LLM judges \(x_i\) and \(x_j\) to belong to the same semantic category. The LLM is not asked to rank candidates or assign category labels; instead, it directly determines whether each candidate is semantically consistent with the anchor, based on their underlying meaning rather than surface-form similarity.

The verified candidate set is
$$
\mathcal C_i^{\mathrm{LLM}}
=
\{x_j\in\mathcal S_i\mid g(x_i,x_j)=1\}.
$$

Only candidates judged to be semantically consistent with the anchor are retained for subsequent positive construction.
If \(\mathcal C_i^{\mathrm{LLM}}\) is empty, we sample one neighbor uniformly from \(\mathcal N_K(x_i)\); empty-pool rates are reported in Appendix~\ref{app:llm-reuse}.
A simplified example of the verification interface is shown below:

\begin{tcolorbox}[
  title=LLM semantic verification,
  fonttitle=\small\bfseries,
  fontupper=\small,
  width=0.86\linewidth,
  center,
  colback=white,
  colframe=promptblue,
  coltitle=white,
  colbacktitle=promptblue,
  boxrule=0.6pt,
  arc=1pt,
  left=5pt,
  right=5pt,
  top=3pt,
  bottom=3pt,
]

\textbf{Anchor:} \(x_a\)

\textbf{Candidates:} \(x_1,\;x_2,\;x_3,\;x_4\)

\textbf{Task:} Identify candidates that share the same underlying semantic category as the anchor. Judge by the underlying meaning rather than surface-form similarity.

\textbf{Output:} \texttt{{"same": [1,3]}}

\end{tcolorbox}
The full prompt is in Appendix~\ref{app:prompt}.

\textbf{Efficient LLM supervision.}
Because LLM verification is substantially more expensive than model-based neighborhood construction, we perform semantic annotation only at a small number of early training stages rather than throughout training. Each stage samples a new anchor set \(\mathcal A\) with \(\lvert\mathcal A\rvert=\lfloor\rho N\rfloor\), and the verified relations from all stages are accumulated in one cache. This cache is reused in subsequent training stages, avoiding redundant LLM queries (Appendix~\ref{app:llm-reuse}).

\subsection{Reliable Positive Mining for Unqueried Anchors}
\label{sec:mutual}
For unqueried anchors \(x_i\notin\mathcal A\), let \(\hat y_i\) be the current cluster pseudo-label of \(x_i\). We restrict \(\mathcal N_K(x_i)\) to same-cluster neighbors in rank order and set \(x_i^{\mathrm{mut}}\) to the nearest mutual neighbor in this pool, i.e., the first cluster-consistent mutual neighbor~\citep{brito1997connectivity,vangansbeke2020scan}. If no mutual neighbor exists, we use the nearest same-cluster neighbor.

\subsection{Contrastive Objective}
\label{sec:contrastive}

We use the same supervised contrastive objective introduced in Sec.~\ref{sec:ncl}. The only modification is how the positive relation is selected. For LLM-path anchors we uniformly sample one verified candidate; for unqueried anchors we use the first cluster-consistent mutual neighbor:

$$
x_i^+ =
\begin{cases}
\operatorname{Sample}(\mathcal C_i^{\mathrm{LLM}}), & x_i\in\mathcal A,\\
x_i^{\mathrm{mut}}, & \text{otherwise}.
\end{cases}
$$

We then encode the anchor and its selected neighbor as a positive pair and optimize them with the same objective as NCL.

\begin{table*}[t]
\centering
\caption{Main comparison (ACC/ARI/NMI, \%).
Best in \textbf{bold}, second best \underline{underlined}.
Avg.\ is the mean of the nine scores per KCR.
DiPo reports the mean over three seeds; some baseline numbers are from~\citep{zou-etal-2026-active}.}
\label{tab:main}
\scriptsize
\setlength{\tabcolsep}{2.4pt}
\renewcommand{\arraystretch}{1.12}
\begin{tabular}{cl ccc ccc ccc c}
\toprule
\multirow{2}{*}{\textbf{KCR}} & \multirow{2}{*}{\textbf{Method}}
& \multicolumn{3}{c}{\textbf{CLINC}}
& \multicolumn{3}{c}{\textbf{BANKING}}
& \multicolumn{3}{c}{\textbf{StackOverflow}}
& \multirow{2}{*}{\textbf{Avg.}} \\
\cmidrule(lr){3-5}\cmidrule(lr){6-8}\cmidrule(lr){9-11}
 & & ACC & ARI & NMI & ACC & ARI & NMI & ACC & ARI & NMI & \\
\midrule
\multirow{11}{*}{25\%}
& DeepAligned~\citep{zhang2021discovering}
& 74.07 & 64.63 & 88.97 & 49.08 & 37.62 & 70.50 & 54.50 & 37.96 & 50.86 & 58.69 \\
& MTP-CLNN~\citep{zhang-etal-2022-new}
& 83.26 & 76.20 & 93.17 & 65.06 & 52.91 & 80.04 & 74.70 & 54.80 & 73.35 & 72.61 \\
& GCD~\citep{vaze2022gcd}
& 82.31 & 75.45 & 92.94 & 69.64 & 58.30 & 82.17 & 81.60 & 65.90 & 78.76 & 76.34 \\
& ProbNID~\citep{zhou-etal-2023-probabilistic}
& 71.56 & 63.25 & 89.21 & 55.75 & 44.25 & 74.37 & 54.10 & 38.10 & 53.70 & 60.48 \\
& USNID~\citep{zhang2023usnid}
& 83.12 & 77.95 & 94.17 & 65.85 & 56.53 & 81.94 & 75.76 & 65.45 & 74.91 & 75.08 \\
& SimGCD~\citep{wen2023simgcd}
& 84.44 & 77.53 & 93.44 & 69.55 & 57.86 & 81.71 & 79.80 & 65.19 & 79.09 & 76.51 \\
& CsePL~\citep{liang-liao-2023-clusterprompt}
& 86.16 & 79.65 & 94.07 & 71.06 & 60.36 & 83.22 & 79.47 & 64.92 & 74.88 & 77.09 \\
& ALUP~\citep{liang-etal-2024-actively}
& 88.40 & 82.44 & 94.84 & 74.61 & 62.64 & 84.06 & 82.20 & 64.54 & 76.58 & 78.92 \\
& Loop~\citep{an-etal-2024-generalized}
& 86.58 & 80.67 & 94.38 & 71.40 & 60.95 & 83.37 & 82.20 & 66.29 & 79.10 & 78.33 \\
& DeLFGCD~\citep{zou-etal-2026-active}
& \underline{91.51} & \underline{87.07} & \underline{96.27} & \underline{76.98} & \underline{66.00} & \underline{85.62} & \underline{84.10} & \underline{71.01} & \underline{80.90} & \underline{82.16} \\
\rowcolor{diporow}
& \textbf{DiPo (ours)}
& \textbf{93.57} & \textbf{89.31} & \textbf{96.75} & \textbf{79.02} & \textbf{69.41} & \textbf{86.92} & \textbf{87.00} & \textbf{74.34} & \textbf{81.90} & \textbf{84.25} \\
\midrule
\multirow{11}{*}{50\%}
& DeepAligned~\citep{zhang2021discovering}
& 80.70 & 72.56 & 91.59 & 59.38 & 47.95 & 76.67 & 74.52 & 57.62 & 68.28 & 69.92 \\
& MTP-CLNN~\citep{zhang-etal-2022-new}
& 86.18 & 80.17 & 94.30 & 70.97 & 60.17 & 83.42 & 80.36 & 62.24 & 76.66 & 77.16 \\
& GCD~\citep{vaze2022gcd}
& 86.53 & 81.06 & 94.60 & 74.42 & 63.83 & 84.84 & 85.60 & 72.20 & 80.12 & 80.36 \\
& ProbNID~\citep{zhou-etal-2023-probabilistic}
& 82.62 & 75.27 & 92.72 & 63.02 & 50.42 & 77.95 & 73.20 & 62.46 & 74.54 & 72.47 \\
& USNID~\citep{zhang2023usnid}
& 87.22 & 82.87 & 95.45 & 73.27 & 63.77 & 85.05 & 82.06 & 71.63 & 78.77 & 80.01 \\
& SimGCD~\citep{wen2023simgcd}
& 87.24 & 81.65 & 94.83 & 74.42 & 64.17 & 85.08 & 82.00 & 70.67 & 80.44 & 80.06 \\
& CsePL~\citep{liang-liao-2023-clusterprompt}
& 88.66 & 83.14 & 95.09 & 76.94 & 66.66 & 85.65 & 85.68 & 71.99 & 80.28 & 81.57 \\
& ALUP~\citep{liang-etal-2024-actively}
& 90.53 & 84.84 & 95.97 & 79.45 & 68.78 & 86.79 & 86.70 & 73.85 & 81.45 & 83.15 \\
& Loop~\citep{an-etal-2024-generalized}
& 90.98 & 85.15 & 95.59 & 75.06 & 65.70 & 85.43 & 85.90 & 72.45 & 80.56 & 81.87 \\
& DeLFGCD~\citep{zou-etal-2026-active}
& \underline{94.53} & \underline{90.79} & \underline{97.12} & \underline{80.26} & \underline{70.40} & \underline{87.65} & \textbf{89.40} & \textbf{78.92} & \textbf{85.04} & \underline{86.01} \\
\rowcolor{diporow}
& \textbf{DiPo (ours)}
& \textbf{95.58} & \textbf{92.26} & \textbf{97.60} & \textbf{83.00} & \textbf{73.36} & \textbf{88.68} & \underline{88.85} & \underline{78.11} & \underline{83.92} & \textbf{86.82} \\
\bottomrule
\end{tabular}
\end{table*}

\section{Experiments}
\subsection{Experimental Setup}

\textbf{Datasets and Metrics.}
We evaluate on three standard text GCD benchmarks, BANKING~\citep{casanueva-etal-2020-efficient}, CLINC~\citep{larson-etal-2019-evaluation}, and StackOverflow~\citep{xu-etal-2015-short}, under KCR$=$25\% and $50\%$. Following prior work~\citep{vaze2022gcd,zhang-etal-2022-new,zou-etal-2026-active}, within each known category we label 10\% of the training instances and use the same train/validation/test splits. We report clustering accuracy (ACC), adjusted Rand index (ARI), and normalized mutual information (NMI); dataset statistics and metric definitions are in Appendix~\ref{app:data-metrics}.

\textbf{Baselines.}
Baselines include conventional GCD methods without LLM feedback (GCD~\citep{vaze2022gcd}, SimGCD~\citep{wen2023simgcd}, DeepAligned~\citep{zhang2021discovering}, MTP-CLNN~\citep{zhang-etal-2022-new}, ProbNID~\citep{zhou-etal-2023-probabilistic}, USNID~\citep{zhang2023usnid}, and CsePL~\citep{liang-liao-2023-clusterprompt}) and recent LLM-assisted methods (ALUP~\citep{liang-etal-2024-actively}, Loop~\citep{an-etal-2024-generalized}, and DeLFGCD~\citep{zou-etal-2026-active}).

\textbf{Implementation Details.}
We use BERT~\citep{devlin-etal-2019-bert} as the backbone and Qwen3.5-Flash as the default LLM annotator. Following prior text GCD setups~\citep{zhang-etal-2022-new,an-etal-2024-generalized,zou-etal-2026-active}, we first pretrain with cross-entropy on labeled known-class samples and masked language modeling on all training instances, then run discovery-stage contrastive learning. Key defaults include annotation ratio \(\rho\) (0.2 on BANKING; 0.1 on CLINC/StackOverflow), candidate size \(M{=}30\), Top-$K$ of 100/120/500 on BANKING/CLINC/StackOverflow, three early LLM rounds, and cluster-consistent mutual neighbors for unqueried anchors; full settings are in Appendix~\ref{app:hyperparams}.

\subsection{Main Results}

In Table~\ref{tab:main}, DiPo attains the highest nine-metric average at both KCR$=$25\% and $50\%$, ahead of the strongest LLM-assisted baseline DeLFGCD.
On CLINC and BANKING it improves every reported ACC/ARI/NMI entry over DeLFGCD; the gains are larger on BANKING, consistent with its fine-grained intents and less reliable local neighborhoods (Sec.~\ref{sec:reliability}).
On StackOverflow at KCR$=$25\%, DiPo remains best on all three metrics.
At KCR$=$50\% it is slightly behind DeLFGCD on StackOverflow alone (e.g., 88.85 vs.\ 89.40 ACC), yet still ranks second on that dataset and keeps the best overall average.
The smaller StackOverflow headroom matches later ablations: verify+expanded yields a smaller ACC gain there than on CLINC or BANKING (Table~\ref{tab:ablation}).
StackOverflow uses coarser topic categories, so less-local positives have less room to help once local neighborhoods are already reliable.

\subsection{Ablation and Analysis}
\label{sec:ablation}

\begin{wraptable}{r}{0.52\linewidth}
\centering
\caption{Reliability$\times$diversity cross ablation at KCR$=$25\% (\%).
Results are from single-seed runs.
Verify: LLM verification vs.\ none (NCL).
Pool: local / expanded Top-$K$ ($50$/$100$ on BANKING, $50$/$120$ on CLINC, $300$/$500$ on StackOverflow).
$\Delta$ACC vs.\ NCL+local on the same dataset.
Bold: verify + expanded (default DiPo).}
\label{tab:ablation}
\scriptsize
\setlength{\tabcolsep}{2.2pt}
\renewcommand{\arraystretch}{1.08}
\begin{tabular}{ll l ccc c}
\toprule
\textbf{Dataset} & \textbf{Verify} & \textbf{Pool}
& ACC & ARI & NMI & $\Delta$ACC \\
\midrule
\multirow{4}{*}{CLINC}
& No & local & 87.16 & 81.35 & 94.51 & -- \\
& No & expanded & 88.04 & 81.10 & 94.43 & $+0.9$ \\
& Yes & local & 86.80 & 80.41 & 94.12 & $-0.4$ \\
& Yes & expanded & \textbf{93.69} & \textbf{89.57} & \textbf{96.80} & $\mathbf{+6.5}$ \\
\midrule
\multirow{4}{*}{BANKING}
& No & local & 68.93 & 58.63 & 82.35 & -- \\
& No & expanded & 68.28 & 56.02 & 81.21 & $-0.7$ \\
& Yes & local & 73.67 & 63.37 & 84.90 & $+4.7$ \\
& Yes & expanded & \textbf{79.38} & \textbf{69.53} & \textbf{87.29} & $\mathbf{+10.5}$ \\
\midrule
\multirow{4}{*}{StackOverflow}
& No & local & 83.40 & 66.94 & 78.62 & -- \\
& No & expanded & 82.20 & 67.02 & 77.79 & $-1.2$ \\
& Yes & local & 83.80 & 69.62 & 80.65 & $+0.4$ \\
& Yes & expanded & \textbf{87.60} & \textbf{75.58} & \textbf{82.30} & $\mathbf{+4.2}$ \\
\bottomrule
\end{tabular}
\end{wraptable}
Table~\ref{tab:ablation} studies the trade-off between reliability and diversity introduced in Sec.~\ref{sec:rethinking} at KCR$=$25\%.
We cross \emph{Verify} (LLM relational verification on vs.\ off) with \emph{Pool} (local vs.\ expanded Top-$K$).
Without verification the setup reduces to NCL; with verification it follows DiPo's LLM path over the chosen pool, while unqueried anchors keep the default mutual neighbor.

\textbf{Reliability and diversity are complementary.}
Without verification, expanding the pool does not help and can hurt (BANKING $-0.7$, StackOverflow $-1.2$ ACC), matching the purity drop in Sec.~\ref{sec:reliability}.
Verification with a local pool helps less than with an expanded pool: on CLINC, verify+local even falls slightly below NCL+local, since a narrow pool yields few same-class candidates beyond the nearest ranks and verification can discard useful near neighbors.
Verify+expanded is best on every dataset. The step from verify+local to verify+expanded yields the largest additional gains (CLINC $+6.9$, BANKING $+5.7$, StackOverflow $+3.8$ ACC).

\textbf{Does the LLM path help?}
In the ``w/o LLM path'' setting of Table~\ref{tab:variant}, every anchor uses the nearest cluster-consistent mutual neighbor, with no LLM path.
Scores drop on all three datasets: mutual retrieval gives reliable local positives, but this signal alone is not enough for strong discovery.

\begin{wraptable}{r}{0.58\linewidth}
\centering
\caption{Path and sampling ablation at KCR$=$25\% (ACC/ARI/NMI, \%). Results are from single-seed runs. 
$^\dagger$Default DiPo; best per block and column in \textbf{bold}.}
\label{tab:variant}
\tiny
\setlength{\tabcolsep}{2.0pt}
\renewcommand{\arraystretch}{1.08}
\begin{tabular}{ll ccc ccc ccc}
\toprule
\multirow{2}{*}{\textbf{Component}} & \multirow{2}{*}{\textbf{Setting}}
& \multicolumn{3}{c}{\textbf{CLINC}}
& \multicolumn{3}{c}{\textbf{BANKING}}
& \multicolumn{3}{c}{\textbf{StackOverflow}} \\
\cmidrule(lr){3-5}\cmidrule(lr){6-8}\cmidrule(lr){9-11}
 & & ACC & ARI & NMI & ACC & ARI & NMI & ACC & ARI & NMI \\
\midrule
\shortstack[l]{w/o LLM\\path} & Mutual
& 87.64 & 80.92 & 94.45 & 68.67 & 56.98 & 81.49 & 84.80 & 70.19 & 79.07 \\
\midrule
\multirow{3}{*}{\shortstack[l]{Unqueried\\path}}
& Mutual$^\dagger$
& \textbf{93.69} & \textbf{89.57} & \textbf{96.80} & \textbf{79.38} & \textbf{69.53} & \textbf{87.29} & \textbf{87.60} & \textbf{75.58} & \textbf{82.30} \\
& Random
& 92.04 & 86.75 & 96.05 & 74.94 & 64.68 & 85.06 & 82.60 & 66.02 & 76.94 \\
& Front
& 92.67 & 88.03 & 96.37 & 78.73 & 68.47 & 86.43 & 83.30 & 66.80 & 78.15 \\
\midrule
\multirow{3}{*}{\shortstack[l]{Candidate\\sampling}}
& Random$^\dagger$
& \textbf{93.69} & \textbf{89.57} & \textbf{96.80} & 79.38 & \textbf{69.53} & \textbf{87.29} & \textbf{87.60} & \textbf{75.58} & \textbf{82.30} \\
& Front
& 91.73 & 86.82 & 96.22 & 74.29 & 63.92 & 85.02 & 85.40 & 71.29 & 79.73 \\
& Rear
& 90.93 & 86.11 & 95.72 & \textbf{79.81} & 69.45 & 86.70 & 86.30 & 73.22 & 80.74 \\
\bottomrule
\end{tabular}
\end{wraptable}
\textbf{How should unqueried anchors be supervised?}
With the LLM path fixed at default, we vary only the unqueried positive: Mutual$^\dagger$ (nearest cluster-consistent mutual neighbor), Random, or Front (same-cluster without mutual retrieval; Front draws from the closest third of ranks).
Mutual is strongest; Random and Front underperform, most clearly on BANKING and StackOverflow.
Both alternatives remove the mutual-neighbor requirement and keep only a same-cluster neighbor, and Random further widens the pool, admitting more noise.
The Mutual advantage is larger when known categories are scarce (Appendix~\ref{app:mutual-lowkcr}).

\textbf{Where should LLM candidates be explored?}
With unqueried Mutual fixed, we draw $M$ LLM-path candidates from Top-$K$ by Random$^\dagger$ (uniform), Front (closest third), or Rear (farthest third).
Front is consistently weaker than Random, matching Sec.~\ref{sec:diversity}: useful same-class candidates are not confined to the nearest ranks.
Rear stays close to Random on BANKING and StackOverflow.
Default DiPo pairs random sampling of $M$ candidates on the LLM path with mutual neighbors on the unqueried path.

\begin{wrapfigure}{r}{0.52\linewidth}
\centering
\includegraphics[width=\linewidth]{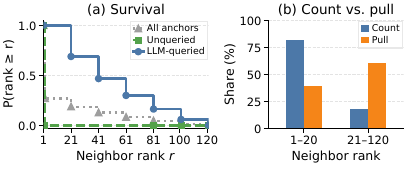}
\caption{\textbf{Where DiPo positives come from} (CLINC, KCR$=$25\%).
(a)~Selected-positive rank survival for all, LLM-path, and unqueried anchors.
(b)~Count vs.\ InfoNCE pull share.
Unqueried positives concentrate at rank 1; the rank${>}$20 tail is from the LLM path and carries most of the pull.}
\label{fig:pos_mech}
\end{wrapfigure}
\textbf{Less-local positives come from the LLM path.}
Fig.~\ref{fig:pos_mech} shows positive ranks under default DiPo on CLINC at KCR$=$25\%.
Unqueried positives concentrate at rank 1, so the mutual rule stays local.
LLM-path positives keep a long rank tail: nearly all selected neighbors beyond rank 20 come from this path.
These less-local pairs are only 18.3\% of selected positives on CLINC, yet they contribute 60.4\% of the InfoNCE pull (Appendix~\ref{app:hardpos-grad} reports all three datasets).
The two paths play complementary roles. Mutual neighbors supply reliable local positives, while LLM verification over randomly sampled candidates recovers the less-local same-class pairs that carry most of the attractive weight. This matches the Front gap in Table~\ref{tab:variant} and the diversity claim in Sec.~\ref{sec:diversity}.

\begin{wraptable}{r}{0.6\linewidth}
\centering
\caption{Known vs.\ novel discovery on BANKING (\%).
Best in each column in \textbf{bold}.
``--'': DeLFGCD unavailable at KCR$=$50\% under matched reporting.}
\label{tab:known_novel_cmp}
\scriptsize
\setlength{\tabcolsep}{2.4pt}
\renewcommand{\arraystretch}{1.08}
\begin{tabular}{l ccc ccc}
\toprule
\multirow{2}{*}{\textbf{Method}}
& \multicolumn{3}{c}{\textbf{KCR$=$25\%}}
& \multicolumn{3}{c}{\textbf{KCR$=$50\%}} \\
\cmidrule(lr){2-4}\cmidrule(lr){5-7}
 & H-score & Known & Novel & H-score & Known & Novel \\
\midrule
GCD~\citep{vaze2022gcd}
& 44.31 & 63.68 & 33.97 & 47.48 & 71.64 & 35.51 \\
MTP-CLNN~\citep{zhang-etal-2022-new}
& 51.18 & 67.28 & 41.30 & 56.71 & 76.43 & 45.08 \\
ALUP~\citep{liang-etal-2024-actively}
& 73.18 & 75.39 & 71.10 & 77.69 & 79.87 & 75.62 \\
Loop~\citep{an-etal-2024-generalized}
& 72.80 & 76.88 & 69.14 & 75.48 & 82.54 & 69.53 \\
DeLFGCD~\citep{zou-etal-2026-active}
& 77.62 & \textbf{80.92} & 74.57 & -- & -- & -- \\
\textbf{DiPo (ours)}
& \textbf{79.27} & 79.08 & \textbf{79.47} & \textbf{83.02} & \textbf{83.42} & \textbf{82.63} \\
\bottomrule
\end{tabular}
\end{wraptable}
\textbf{Known versus novel discovery.}
Table~\ref{tab:known_novel_cmp} reports H-score and known-/novel-class ACC on BANKING at KCR$=$25\% and $50\%$ under Loop's protocol~\citep{an-etal-2024-generalized} with default DiPo.
DiPo attains the best H-score and novel-class ACC at KCR$=$25\%, while DeLFGCD has higher known-class ACC; DiPo leads on every reported entry at $50\%$.
Under DiPo, novel-class ACC stays close to known-class ACC; Loop and DeLFGCD show larger gaps between known and novel categories at KCR$=$25\% (7.74 and 6.35 ACC).
This pattern matches Sec.~\ref{sec:reliability}: novel-class neighborhoods are less pure, so verified less-local positives matter most where labeled exemplars are absent.
Full known/novel breakdowns and method-level BANKING curves are in Appendix~\ref{app:known-novel} and Appendix~\ref{app:cmp-loop}; additional KCR settings relative to NCL are in Appendix~\ref{app:broader-kcr}.

\begin{figure}[t]
\centering
\includegraphics[width=\linewidth]{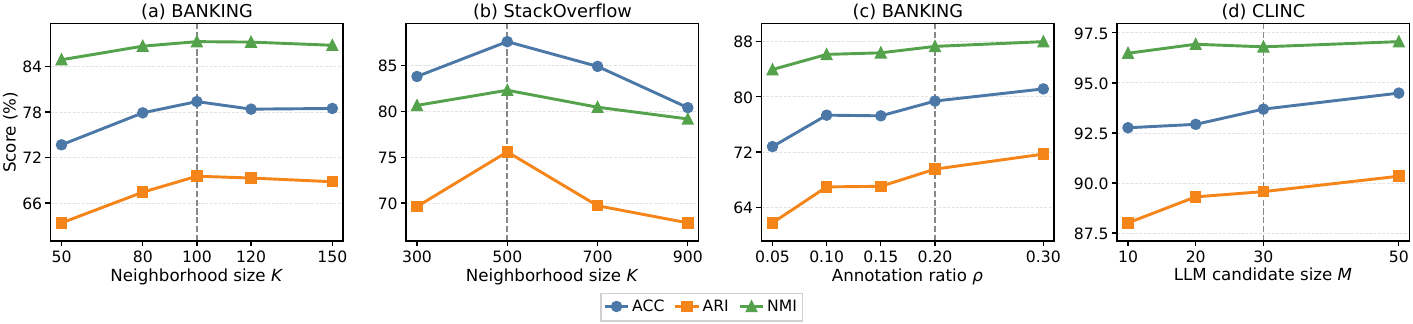}
\caption{\textbf{Hyperparameter sensitivity.}
(a) Top-$K$ on BANKING, (b) Top-$K$ on StackOverflow, (c) annotation ratio $\rho$ on BANKING, and (d) candidate size $M$ on CLINC. All sweeps evaluate DiPo at KCR$=$25\%, varying one parameter while keeping the remaining settings fixed. Dashed lines mark the defaults.}
\label{fig:hyperparams}
\end{figure}
\textbf{Hyperparameter sensitivity.}
The oracle study in Sec.~\ref{sec:reliability} shows diminishing gains from neighborhood expansion when positives are reliable. This motivates using the average class size $N/C$ as a reference for selecting $K$ ($N$: training instances; $C$: categories), while limiting expansion for datasets with larger classes, where a smaller candidate pool may already provide sufficiently diverse positives.
Fig.~\ref{fig:hyperparams}(a--b) examines sensitivity to $K$ under DiPo. On BANKING, performance improves as $K$ approaches the average class size and remains relatively stable around this scale. On StackOverflow, expanding the neighborhood beyond $K=500$ does not yield further gains. These observations are consistent with our selection rationale. We keep the selected $K$ values fixed across KCR settings and random seeds.

Fig.~\ref{fig:hyperparams}(c--d) varies the two knobs that set the LLM budget: the fraction $\rho$ of anchors queried per early round, and the number $M$ of candidates verified per queried anchor.
On BANKING (c), ACC, ARI, and NMI rise as $\rho$ grows from 0.05 to 0.30, with most of the gain secured by our default $\rho{=}0.20$ and smaller returns beyond it. We therefore keep $\rho{=}0.20$ on BANKING, and use $\rho{=}0.10$ on CLINC and StackOverflow.
On CLINC (d), $M$ has only a mild effect: scores are already strong at $M{=}10$ and improve gradually through $M{=}50$. We fix $M{=}30$ across datasets as a practical balance of cost and accuracy.

\begin{wraptable}{r}{0.45\linewidth}
\centering
\caption{LLM relation-label quality (Qwen3.5-Flash) at KCR$=$25\%.}
\label{tab:llm_quality}
\footnotesize
\setlength{\tabcolsep}{3pt}
\renewcommand{\arraystretch}{1.15}
\begin{tabular}{lcccc}
\toprule
Dataset & Prec. & Rec. & F1 & Acc. \\
\midrule
BANKING & 0.74 & 0.81 & 0.77 & 0.78 \\
CLINC & 0.96 & 0.81 & 0.88 & 0.85 \\
StackOverflow & 0.95 & 0.90 & 0.92 & 0.90 \\
\bottomrule
\end{tabular}
\end{wraptable}
\textbf{LLM annotation quality.}
Table~\ref{tab:llm_quality} reports pairwise same-or-different predictions scored against ground-truth category equality with same-class as the positive label.
CLINC and StackOverflow show high precision and recall; BANKING is harder, with precision 0.74 and recall 0.81.
The annotator is imperfect on this fine-grained benchmark, yet verify+expanded still yields the largest gains on BANKING in Table~\ref{tab:ablation}.
This supports using the LLM for relational verification over an expanded pool even when its pairwise labels are imperfect.
Full KCR breakdowns are in Appendix~\ref{app:llm}.

\section{Related Work}

\textbf{Conventional Generalized Category Discovery.}
Given limited labeled examples of known categories, GCD~\citep{vaze2022gcd,cao2022open-world} aims to recognize instances of known categories and cluster those of novel categories within the same unlabeled set.
One line of work focuses on learning clustering-friendly representations. MTP-CLNN~\citep{zhang-etal-2022-new} uses neighborhood contrastive learning, while USNID~\citep{zhang2023usnid} combines contrastive learning with iterative clustering.
A complementary line of work uses pseudo-labels to supervise category prediction on unlabeled instances. DeepAligned~\citep{zhang2021discovering} aligns cluster assignments across training epochs, and KTN~\citep{shi2024ktn} refines pseudo-labels by transferring knowledge from known to novel categories based on similarities between category prototypes. SimGCD~\citep{wen2023simgcd} combines self-distillation with mean entropy regularization to mitigate prediction bias.
Despite these advances, limited supervision makes it difficult to obtain reliable training signals for unlabeled instances, especially those from novel categories.

\textbf{LLMs for Category Discovery.}
Recent methods use LLMs~\citep{brown2020language} to provide semantic supervision beyond what the current embedding model can reliably infer.
Category cues guide pseudo-label assignment through matches to cluster representatives or descriptions~\citep{liang-etal-2024-actively,zou-etal-2026-active}. Active learning and label propagation help extend the benefits of a limited query budget~\citep{liang-etal-2024-actively,fan2025ligd}.
Relational cues guide the selection of positive pairs for contrastive learning~\citep{fan-etal-2024-lanid,an-etal-2024-generalized,zou-etal-2026-active}. Loop and DeLFGCD focus on uncertain or locally inconsistent anchors to improve the reliability of selected positives.
However, restricting candidates to nearby instances or clusters that dominate the local neighborhood limits coverage of less-similar same-class pairs even when LLM judgments are correct.
Our oracle study shows that positive diversity matters even when all positives are reliable.
DiPo therefore treats the neighborhood as a candidate pool and selectively applies LLM verification to an expanded pool to recover reliable same-class positives beyond the immediate neighborhood.
Appendix~\ref{app:related} compares enrichment-based variants and specific query formats.

\section{Conclusion}
Positive supervision in text GCD requires both semantic reliability and diversity. False-positive neighbors harm discovery, yet even ground-truth-consistent positives remain weak when they are drawn only from a narrow neighborhood. DiPo treats the neighborhood as a candidate pool, verifies a fraction of anchors with an LLM over an expanded neighborhood, and uses cluster-consistent mutual neighbors for the rest. On BANKING, CLINC, and StackOverflow, it attains the best average performance among strong LLM-assisted baselines, with larger gains on novel categories that narrow the gap between known and novel categories.

\subsection*{AI use statement}

Large language models (LLMs) and LLM-based coding agents were used to assist with the implementation of DiPo and the preparation of plotting scripts. In addition, LLMs were used to assist with translation and language editing to improve the clarity, conciseness, and readability of the manuscript. As part of the proposed method, LLMs were also employed to provide semantic supervision by determining whether pairs of instances belong to the same semantic category. The authors manually reviewed the AI-assisted code to verify its correctness and consistency with the proposed method, and reviewed all AI-assisted manuscript revisions to ensure that they preserved the intended scientific meaning. Cursor and OpenAI Codex were used to assist with code implementation and manuscript preparation.

\subsection*{Reproducibility statement}

Dataset statistics, metric definitions, and splits are in Appendix~\ref{app:data-metrics}; core hyperparameters are in Appendix~\ref{app:hyperparams}; seed-wise standard deviations for Table~\ref{tab:main} are in Appendix~\ref{app:seeds}; and LLM prompts are in Appendix~\ref{app:prompt}.
Code is available at \href{https://github.com/fhzzz/DiPo}{DiPo}.

\section*{Acknowledgments}

This work was supported in part by the National Natural Science Foundation of China under Grant~62372269 and in part by the Shandong Provincial Natural Science Foundation under Grant~ZR2024QF158.

\appendix

\section{Datasets and Evaluation Metrics}
\label{app:data-metrics}

\subsection{Datasets and Splits}

We follow the standard text GCD protocol on three benchmarks (Table~\ref{tab:datasets}).
\textbf{BANKING}~\citep{casanueva-etal-2020-efficient} is a fine-grained banking customer-service corpus with 77 intents and about 13K utterances.
Queries are short, domain-specific, and often lexically similar across intents (e.g., card, transfer, and balance-related requests), so category boundaries are subtle and early neighborhood structure is especially noisy.
\textbf{CLINC}~\citep{larson-etal-2019-evaluation} is a multi-domain personal-assistant intent set with 150 categories and 22.5K utterances spanning everyday domains such as banking, travel, and weather.
It is comparatively balanced and less vertically specialized than BANKING, but the large category inventory still stresses open-set discovery under scarce known-class labels.
\textbf{StackOverflow}~\citep{xu-etal-2015-short} uses 20 topic-tag categories over 20K short question titles from a technical QA forum.
Unlike the dialogue-intent datasets, categories are programming topics rather than user intents; titles are terse and jargon-heavy, and we report it under the standard text GCD protocol for comparability with prior work.
For each dataset the main experiments use KCR$=$25\% and $50\%$; we additionally report KCR$=$5\% and $10\%$ in Appendix~\ref{app:broader-kcr}.
Within each known category, 10\% of the training instances are labeled; all other training instances are unlabeled and may belong to known or novel categories.
We use the same train/validation/test splits as prior work~\citep{vaze2022gcd,zhang-etal-2022-new,zou-etal-2026-active}. At test time, the learned embeddings are clustered with $k$-means into $C$ groups, using the ground-truth number of categories.

\begin{table}[h]
\centering
\caption{Dataset statistics. Known/Novel denote the numbers of known and novel categories under each KCR setting.}
\label{tab:datasets}
\small
\setlength{\tabcolsep}{3pt}
\renewcommand{\arraystretch}{1.15}
\begin{tabular}{lccccc}
\toprule
Dataset & Domain & \#Categories & \#Samples & KCR$=$25\% & KCR$=$50\% \\
\midrule
BANKING & Banking & 77 & 13,083 & 19 / 58 & 38 / 39 \\
CLINC & Multi-domain & 150 & 22,500 & 38 / 112 & 75 / 75 \\
StackOverflow & Technical QA & 20 & 20,000 & 5 / 15 & 10 / 10 \\
\bottomrule
\end{tabular}
\end{table}

\subsection{Evaluation Metrics}

Let $\{y_i\}$ denote ground-truth category ids and $\{\hat{y}_i\}$ the cluster assignments. Clustering accuracy (ACC) is defined after optimal permutation alignment between clusters and categories (Hungarian matching):
\begin{equation}
\mathrm{ACC}
=
\max_{p \in \mathcal{P}}
\frac{1}{N}
\sum_{i=1}^{N}
\mathbb{I}\!\left(y_i = p(\hat{y}_i)\right),
\end{equation}
where $\mathcal{P}$ is the set of all permutations of cluster ids. \textbf{ARI} (adjusted Rand index)~\citep{hubert1985comparing} measures agreement between partitions, corrected for chance. \textbf{NMI} (normalized mutual information)~\citep{strehl2002cluster} measures shared information between assignments, normalized to $[0,1]$. Higher is better for all three metrics. For known/novel breakdowns, we restrict evaluation to instances whose ground-truth labels fall in $\mathcal{C}_k$ or $\mathcal{C}_u$ after the same global clustering and Hungarian alignment used for the overall score.

Let $\mathrm{ACC}_k$ and $\mathrm{ACC}_u$ denote these subset accuracies, and let $N_k$ and $N_u$ be the corresponding numbers of test instances. We retain the global Hungarian mapping when computing both subset accuracies, so
\begin{equation}
\mathrm{ACC}_{\mathrm{all}} = \frac{N_k\mathrm{ACC}_k + N_u\mathrm{ACC}_u}{N_k+N_u}.
\end{equation}
Thus, overall ACC lies between the two subset accuracies. The weights are test-instance proportions, rather than KCR itself. ARI and NMI are computed separately on each subset and do not obey this weighted-average identity.
The harmonic mean of the two subset accuracies is the \textbf{H-score},
\begin{equation}
\mathrm{H\text{-}score}
=
\frac{2\,\mathrm{ACC}_k\,\mathrm{ACC}_u}{\mathrm{ACC}_k+\mathrm{ACC}_u}.
\end{equation}
H-score is high only when both subset accuracies are high.

\section{Core Hyperparameters}
\label{app:hyperparams}

Table~\ref{tab:hyperparams} lists the main hyperparameters used in our experiments.
Shared settings are shown once and centered across datasets; dataset-specific entries (neighbor size and annotation ratio \(\rho\)) are listed per column.
Neighbor graphs and cluster assignments are refreshed every 5 epochs; LLM annotation runs for 3 rounds synchronized with early refreshes (epochs 0, 5, 10 under the default schedule).
The default LLM annotator is Qwen3.5-Flash.

\begin{table}[h]
\centering
\caption{Core hyperparameters. Shared values are centered across datasets.}
\label{tab:hyperparams}
\small
\setlength{\tabcolsep}{4pt}
\renewcommand{\arraystretch}{1.15}
\begin{tabular}{lccc}
\toprule
Setting & BANKING & CLINC & StackOverflow \\
\midrule
Top-$K$ neighbors & 100 & 120 & 500 \\
Annotation ratio \(\rho\) & 0.2 & 0.1 & 0.1 \\
\midrule
LLM candidate size $M$ & \multicolumn{3}{c}{30} \\
LLM neighbor pick & \multicolumn{3}{c}{random} \\
Unqueried positive strategy & \multicolumn{3}{c}{mutual} \\
Pretrain LR & \multicolumn{3}{c}{$5{\times}10^{-5}$} \\
Discovery LR & \multicolumn{3}{c}{$1{\times}10^{-5}$} \\
Discovery batch size & \multicolumn{3}{c}{32} \\
Discovery epochs & \multicolumn{3}{c}{120} \\
LLM annotation rounds & \multicolumn{3}{c}{3} \\
Graph refresh interval & \multicolumn{3}{c}{5} \\
Token-replacement prob.\ $p_{\mathrm{rtr}}$ & \multicolumn{3}{c}{0.25} \\
Labeled ratio (within known) & \multicolumn{3}{c}{0.1} \\
\bottomrule
\end{tabular}
\end{table}

\section{LLM Supervision in Category Discovery}
\label{app:related}

We group existing methods by the form of LLM feedback they use and discuss each of the three categories in turn.

\textbf{Semantic enrichment.}
IDAS~\citep{de-raedt-etal-2023-idas} prompts an LLM to write an abstractive description of each utterance and clusters the descriptions.
SynCID~\citep{liang-etal-2024-synergizing} enriches utterances and known intent labels with an LLM, then aligns the enriched text with a smaller encoder.
Neither method assigns a category to an unlabeled instance or forms a training pair from an LLM judgment; both aim to make the text representation itself more reliable before clustering or alignment.

\textbf{Category assignment.}
ALUP~\citep{liang-etal-2024-actively} selects high-uncertainty instances, matches each against representatives of the current clusters, and treats the match as a pseudo-category label that soft-propagates to neighbors.
LIGD~\citep{fan2025ligd} selects hard negatives and central unlabeled instances on a semantic-correlation graph, assigns each selected instance to a known or novel category with a two-stage prompt, and propagates the assignment along the graph.
In both methods the current clustering defines the categories on offer, and propagation extends one assignment beyond the queried instance.

DeLFGCD~\citep{zou-etal-2026-active} also uses this form of feedback: near each centroid the LLM writes a cluster name and description, and a later query aligns an uncertain instance with one of those descriptions.
That alignment is a category decision.
Its instance-level neighbor query is separate and is described below.

\textbf{Relational judgments.}
ClusterLLM~\citep{zhang-etal-2023-clusterllm} studies text clustering.
Given an anchor and two candidates, an LLM identifies which candidate is more similar to the anchor. ClusterLLM uses these triplet judgments to fine-tune a text encoder.
Pairwise judgments of whether two instances belong to the same category then guide the choice of clustering granularity, i.e., the number of clusters.

LANID~\citep{fan-etal-2024-lanid} targets new intent discovery.
It samples utterance pairs from a local $k$NN graph and dense regions identified by DBSCAN, then asks an LLM whether the utterances in each pair share an intent.
LANID uses these pairwise judgments to construct anchor--positive--negative triplets and fine-tunes a lightweight encoder with a triplet margin loss.
The LLM serves as a teacher for the encoder. This setting does not use the labeled examples of known categories available in GCD.

Loop~\citep{an-etal-2024-generalized} uses LLM feedback to correct erroneous neighbor assignments in neighborhood contrastive learning.
Local Inconsistent Sampling keeps anchors whose neighbors disagree with them and whose cluster assignment has high entropy.
Loop draws candidates from the clusters most frequently represented among the anchor's neighbors.
The LLM compares the candidates and selects the single best match for the anchor. Refined Neighborhood Contrastive Learning uses this match as the positive.
A separate query asks the LLM to name novel clusters.

DeLFGCD~\citep{zou-etal-2026-active} selects as anchors the instances with the highest entropy over soft cluster assignments.
For each anchor, it randomly samples $M$ instances from each of the $M$ closest clusters.
The LLM compares the candidates and selects the one most similar to the anchor as the positive for neighborhood contrastive learning.

\textbf{Where DiPo differs.}
Loop and DeLFGCD focus on uncertain anchors and draw candidates from selected clusters.
DiPo samples anchors uniformly from the training set, allowing LLM queries to cover a broader range of anchors.
For each queried anchor, DiPo samples $M$ candidates uniformly from the full expanded Top-$K$ neighborhood, so even same-class instances well beyond the nearest ranks can be verified as positives.
The LLM makes a binary same-or-different judgment for each candidate and may identify multiple matches.
Only one neighbor per anchor serves as a positive in contrastive training.
To reduce the risk of false positives without LLM verification, DiPo selects the nearest cluster-consistent mutual neighbor for each unqueried anchor (Sec.~\ref{sec:mutual}).
Unlike ALUP, LIGD, and the category-alignment path in DeLFGCD, DiPo never asks the LLM to name a class or to match an instance to a cluster description.

\section{Additional Diagnostics for Positive Construction}
\label{app:sec2}

\subsection{Known versus Novel Neighborhood Purity}
\label{app:purity-known-unknown}

\begin{figure}[t]
\centering
\includegraphics[width=\linewidth]{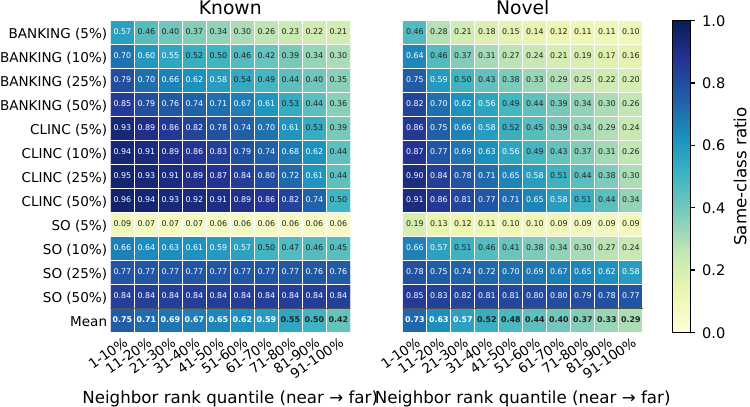}
\caption{\textbf{Neighborhood purity of known and novel anchors.}
Same-class neighbor ratio in successive Top-$K$ rank bins on BANKING, CLINC, and StackOverflow (KCR$=$5\%/10\%/25\%/50\%).
Left: known anchors. Right: novel anchors.
Averaged over the twelve settings, mean purity drops from $0.75$ to $0.42$ for known anchors and from $0.73$ to $0.29$ for novel anchors (nearest 10\% to farthest 10\%).}
\label{fig:purity-ku}
\end{figure}

\begin{wrapfigure}{r}{0.55\linewidth}
\centering
\begin{subfigure}[t]{0.48\linewidth}
\centering
\includegraphics[width=\linewidth]{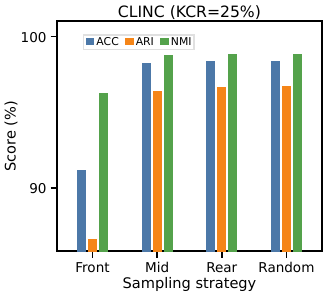}
\caption{CLINC.}
\label{fig:sampling-clinc}
\end{subfigure}%
\hfill
\begin{subfigure}[t]{0.48\linewidth}
\centering
\includegraphics[width=\linewidth]{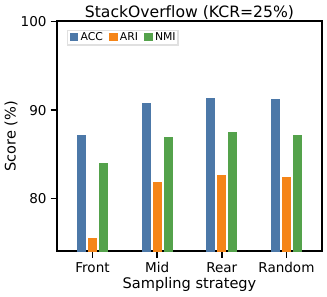}
\caption{StackOverflow.}
\label{fig:sampling-so}
\end{subfigure}
\caption{\textbf{Oracle candidate sampling on CLINC and StackOverflow} (KCR$=$25\%, $M{=}30$).
(a)~CLINC ($K{=}120$). (b)~StackOverflow ($K{=}500$).
Best ACC/ARI/NMI when only the sampled neighbors are ground-truth filtered.
Front is weaker than Mid, Rear, and Random on both datasets.}
\label{fig:sampling-app}
\end{wrapfigure}
Fig.~\ref{fig:purity} pools all anchors. Novel categories have no labeled exemplars, so we repeat the same rank-bin measurement separately for known and novel anchors (Fig.~\ref{fig:purity-ku}). The pretrained encoder is evaluated on BANKING, CLINC, and StackOverflow at KCR$=$5\%, $10\%$, $25\%$, and $50\%$.

As in Sec.~\ref{sec:reliability}, purity falls with neighbor rank on both panels, and the drop is steeper for novel anchors than for known ones. On BANKING and CLINC the two subsets stay close in the nearest bin and separate farther out; absolute levels are lower at KCR$=$5\% and $10\%$ than at higher ratios, most visibly on BANKING. StackOverflow at KCR$=$5\% is an exception: under a one-category known split, both panels stay low across ranks. Neighborhood purity is therefore uneven over the category space, and novel-class neighborhoods degrade more sharply beyond the nearest ranks.

\subsection{Oracle Candidate Sampling on CLINC and StackOverflow}
\label{app:oracle-sampling}

Sec.~\ref{sec:diversity} compares Front, Mid, Rear, and Random sampling on BANKING under an oracle that keeps only same-class pairs among the $M$ sampled neighbors. We repeat that protocol on CLINC and StackOverflow at KCR$=$25\% with $M{=}30$ and the dataset Top-$K$ used in the main experiments (Fig.~\ref{fig:sampling-app}).

Front is the weakest strategy on both datasets. Mid, Rear, and Random stay close to each other and above Front. Every retained pair is ground-truth consistent, and each strategy still contributes one neighborhood positive per anchor, so the gap is not due to purity or to positive count. Thus, as on BANKING, useful same-class relations are not concentrated among the nearest neighbors.

\subsection{t-SNE Training Dynamics}
\label{app:tsne}

\begin{figure}[t]
\centering
\includegraphics[width=\linewidth]{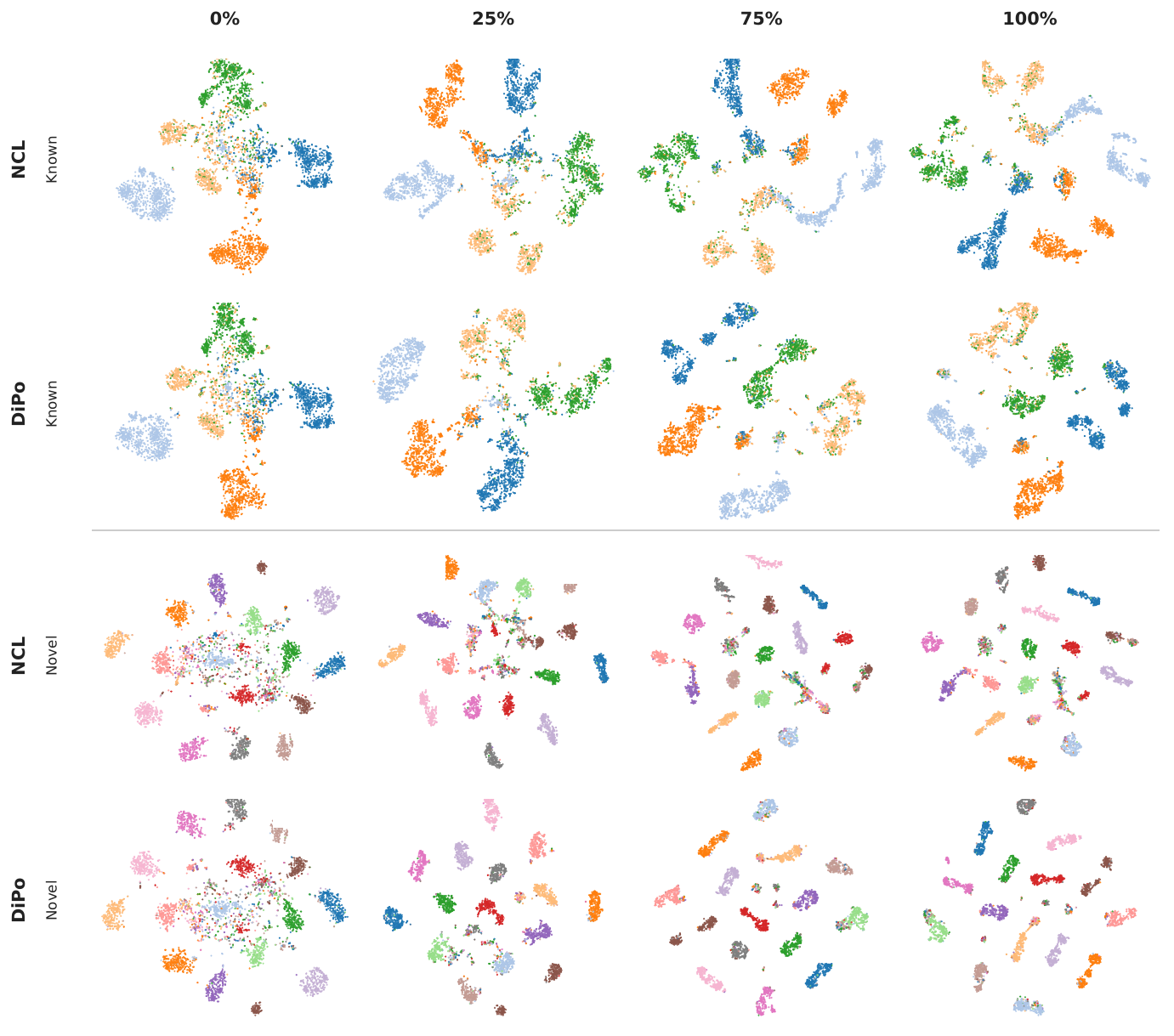}
\caption{\textbf{Discovery embeddings on StackOverflow} (KCR$=$25\%).
Rows: NCL known, DiPo known, NCL novel, DiPo novel.
Columns: start of discovery and $25\%$, $75\%$, and $100\%$ of discovery-stage training.
Under NCL the layout settles early and stays nearly fixed; DiPo yields a clearer separation by the later stages.}
\label{fig:tsne-app}
\end{figure}

Figs.~\ref{fig:motivation} and~\ref{fig:oracle-dynamics} show that removing false-positive neighbors improves accuracy. Fig.~\ref{fig:tsne-app} shows the corresponding embedding geometry on StackOverflow at KCR$=$25\%. Rows are ordered as NCL known, DiPo known, NCL novel, and DiPo novel. Columns are the start of discovery and $25\%$, $75\%$, and $100\%$ of each run, using the saved checkpoint nearest to that fraction of discovery-stage training. Discovery begins from the encoder pretrained with cross-entropy on labeled known-class samples and masked language modeling on all training instances.

Under NCL, most of the reorganization occurs early. Later columns change little for known and novel categories alike, so the geometry induced by neighborhood positives is consolidated and left in place. DiPo reaches a clearer class separation on both subsets by mid and late discovery. The figure compares the resulting embeddings; it does not by itself identify which design choice produces the gap.

\section{Additional Results}
\label{app:other}

\subsection{Known versus Novel Discovery}
\label{app:known-novel}
Table~\ref{tab:known_unknown} reports DiPo known- and novel-class ACC, ARI, and NMI, together with H-score, on all three datasets under KCR$=$5\%/10\%/25\%/50\%/75\%.
Each row uses the same individual run as the corresponding DiPo row in Table~\ref{tab:broader-kcr}. These individual-run results are distinct from the three-seed averages in Table~\ref{tab:main}.
H-score is defined in Appendix~\ref{app:data-metrics}.
The compact BANKING comparison against baselines at KCR$=$25\% and $50\%$ is in Table~\ref{tab:known_novel_cmp}.
Across settings, novel-class ACC stays close to known-class ACC on CLINC. BANKING shows a similarly small gap up to KCR$=$50\%, but at $75\%$ its novel-class ACC is 15.36 points below its known-class ACC.
StackOverflow is more sensitive at low KCR, consistent with its coarser category structure and smaller labeled known-class pool; H-score drops most clearly there at KCR$=$5\%.
Under that split the known subset contains a single ground-truth class; its reported ARI and NMI are both $0.00$, so these values provide limited information about known-class discovery.

\begin{table}[t]
\centering
\caption{Known vs.\ novel discovery of DiPo (\%). H-score is the harmonic mean of known- and novel-class ACC. Subset ACC retains the Hungarian mapping fitted on the full test set; ARI and NMI are computed within each subset. H-scores are calculated from the displayed subset accuracies.}
\label{tab:known_unknown}
\small
\setlength{\tabcolsep}{3.2pt}
\renewcommand{\arraystretch}{1.15}
\begin{tabular}{ll c ccc ccc}
\toprule
\multirow{2}{*}{\textbf{Dataset}} & \multirow{2}{*}{\textbf{KCR}}
& \multirow{2}{*}{\textbf{H-score}}
& \multicolumn{3}{c}{\textbf{Known}}
& \multicolumn{3}{c}{\textbf{Novel}} \\
\cmidrule(lr){4-6}\cmidrule(lr){7-9}
 & & & ACC & ARI & NMI & ACC & ARI & NMI \\
\midrule
\multirow{5}{*}{CLINC}
& 5\% & 94.21 & 97.50 & 97.10 & 97.84 & 91.13 & 86.75 & 96.32 \\
& 10\% & 92.18 & 94.22 & 93.14 & 96.49 & 90.22 & 86.29 & 96.12 \\
& 25\% & 94.19 & 95.26 & 94.05 & 97.36 & 93.15 & 89.75 & 96.79 \\
& 50\% & 95.36 & 96.71 & 94.89 & 98.00 & 94.04 & 92.38 & 97.61 \\
& 75\% & 97.22 & 96.90 & 94.53 & 98.00 & 97.54 & 96.99 & 98.60 \\
\midrule
\multirow{5}{*}{BANKING}
& 5\% & 70.44 & 72.50 & 77.18 & 80.56 & 68.49 & 57.74 & 81.85 \\
& 10\% & 73.18 & 71.88 & 73.79 & 82.98 & 74.53 & 65.87 & 85.72 \\
& 25\% & 79.27 & 79.08 & 76.79 & 86.74 & 79.47 & 73.54 & 88.05 \\
& 50\% & 83.02 & 83.42 & 78.08 & 88.88 & 82.63 & 81.14 & 90.85 \\
& 75\% & 78.91 & 87.33 & 80.43 & 90.42 & 71.97 & 74.37 & 86.71 \\
\midrule
\multirow{5}{*}{StackOverflow}
& 5\% & 12.34 & 8.00 & 0.00 & 0.00 & 26.95 & 11.48 & 26.03 \\
& 10\% & 76.24 & 73.00 & 53.01 & 46.35 & 79.78 & 63.85 & 76.87 \\
& 25\% & 85.41 & 81.60 & 68.96 & 69.05 & 89.60 & 79.28 & 83.80 \\
& 50\% & 88.89 & 90.00 & 83.73 & 85.53 & 87.80 & 79.09 & 81.62 \\
& 75\% & 87.08 & 90.40 & 82.69 & 85.45 & 84.00 & 77.29 & 76.16 \\
\bottomrule
\end{tabular}
\end{table}

\subsection{Comparison with Prior Methods}
\label{app:cmp-loop}

\begin{figure*}[t]
\centering
\includegraphics[width=\textwidth]{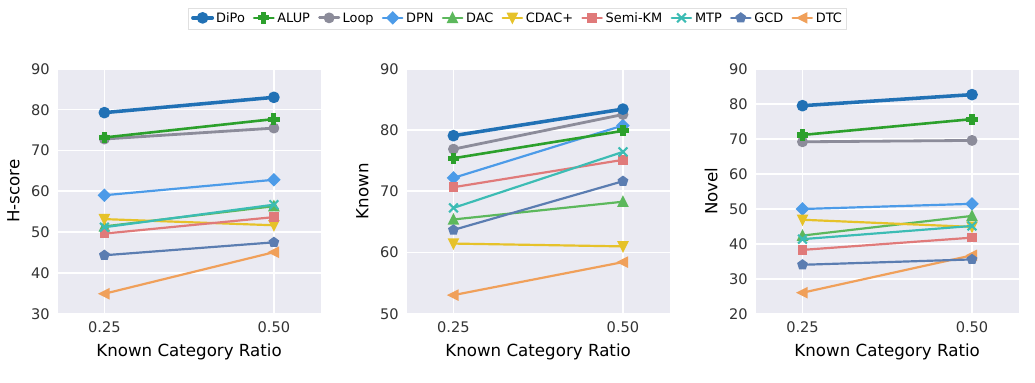}
\caption{\textbf{Known versus novel discovery on BANKING.}
Same layout as Loop's known category ratio comparison: one panel per metric, and one line per method.
DiPo lies above the other methods at both ratios. Its novel-class ACC stays close to its known-class ACC, while the other methods are lower on novel categories.}
\label{fig:cmp-loop}
\end{figure*}

\begin{wrapfigure}{r}{0.35\linewidth}
\centering
\includegraphics[width=\linewidth]{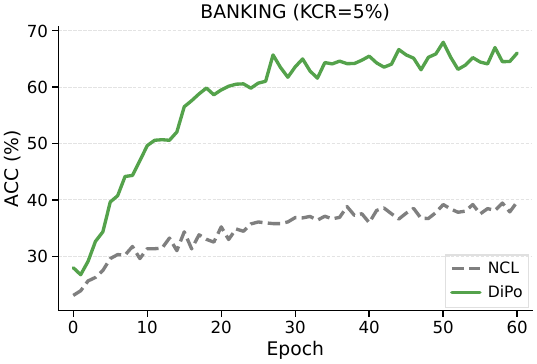}
\caption{\textbf{BANKING at KCR$=$5\%.}
NCL vs.\ DiPo discovery ACC over epochs under the matched protocol.}
\label{fig:banking-kcr05}
\end{wrapfigure}
Fig.~\ref{fig:cmp-loop} evaluates known-class and novel-class discovery on BANKING at KCR$=$25\% and 50\%, in the same three-panel layout as in Loop.
Numbers for the earlier methods are taken from Loop's known category ratio comparison~\citep{an-etal-2024-generalized}; DiPo and ALUP follow the protocol of Table~\ref{tab:known_unknown}.
Table~\ref{tab:known_novel_cmp} reports the same setting in tabular form.

Among the methods plotted, DiPo is highest on every metric at both ratios, and its novel-class ACC stays close to its known-class ACC.
The other methods drop more on novel categories; ALUP is the strongest plotted baseline in H-score and novel-class ACC at both ratios.

\subsection{Broader KCR Coverage}
\label{app:broader-kcr}
\label{app:banking-lowkcr}

The main tables use KCR$=$25\% and $50\%$.
Here we additionally report KCR$=$5\%, $10\%$, and $75\%$, covering five known-category ratios on BANKING, CLINC, and StackOverflow.
We compare against the NCL baseline of Sec.~\ref{sec:ncl} with the same splits, KCR definition, labeled ratio, backbone, and test-time $k$-means with ground-truth~$C$.
On BANKING and CLINC, NCL follows the No+local setting of Table~\ref{tab:ablation} (Top-$K{=}50$, no LLM); on StackOverflow, NCL uses Top-$K{=}500$ without LLM (the dataset default).

\begin{table}[t]
\centering
\caption{DiPo vs.\ NCL across KCR settings (ACC/ARI/NMI, \%).
$\Delta$ACC is DiPo$-$NCL.
NCL: Top-$K{=}50$ (No+local) on BANKING/CLINC; Top-$K{=}500$ without LLM on StackOverflow.
Results are from individual runs: seed 42 except CLINC at 25\% (seed 2), StackOverflow at 10\%/25\% (seed 0), and all datasets at 75\% (seed 2).}
\label{tab:broader-kcr}
\small
\setlength{\tabcolsep}{3.2pt}
\renewcommand{\arraystretch}{1.12}
\begin{tabular}{ll ccc ccc c}
\toprule
\multirow{2}{*}{\textbf{Dataset}} & \multirow{2}{*}{\textbf{KCR}}
& \multicolumn{3}{c}{\textbf{NCL}}
& \multicolumn{3}{c}{\textbf{DiPo}}
& \multirow{2}{*}{\textbf{$\Delta$ACC}} \\
\cmidrule(lr){3-5}\cmidrule(lr){6-8}
 & & ACC & ARI & NMI & ACC & ARI & NMI & \\
\midrule
\multirow{5}{*}{BANKING}
& 5\%  & 40.29 & 27.54 & 62.26 & 68.70 & 59.69 & 82.58 & $+28.41$ \\
& 10\% & 62.79 & 49.44 & 77.69 & 74.25 & 64.72 & 85.20 & $+11.46$ \\
& 25\% & 68.93 & 58.63 & 82.35 & 79.38 & 69.53 & 87.29 & $+10.45$ \\
& 50\% & 77.53 & 66.86 & 85.75 & 83.02 & 73.42 & 88.78 & $+5.49$ \\
& 75\% & 80.49 & 69.04 & 86.36 & 83.54 & 74.25 & 88.73 & $+3.05$ \\
\midrule
\multirow{5}{*}{CLINC}
& 5\%  & 84.62 & 77.46 & 93.49 & 91.47 & 87.12 & 96.43 & $+6.85$ \\
& 10\% & 84.80 & 78.24 & 93.76 & 90.62 & 86.41 & 96.22 & $+5.82$ \\
& 25\% & 87.16 & 81.35 & 94.51 & 93.69 & 89.57 & 96.80 & $+6.53$ \\
& 50\% & 90.04 & 85.12 & 95.69 & 95.38 & 92.17 & 97.59 & $+5.34$ \\
& 75\% & 91.78 & 86.87 & 96.04 & 97.07 & 94.06 & 97.97 & $+5.29$ \\
\midrule
\multirow{5}{*}{StackOverflow}
& 5\%  & 16.20 & 3.09 & 14.96 & 26.00 & 11.44 & 26.14 & $+9.80$ \\
& 10\% & 75.50 & 58.17 & 72.75 & 79.10 & 61.47 & 75.76 & $+3.60$ \\
& 25\% & 81.60 & 63.87 & 75.93 & 87.60 & 75.58 & 82.30 & $+6.00$ \\
& 50\% & 86.20 & 72.93 & 81.14 & 88.90 & 78.27 & 83.98 & $+2.70$ \\
& 75\% & 88.00 & 76.38 & 82.50 & 88.80 & 78.06 & 83.33 & $+0.80$ \\
\bottomrule
\end{tabular}
\end{table}

Table~\ref{tab:broader-kcr} covers all three datasets.
DiPo outperforms matched NCL at every reported KCR.
On BANKING, $\Delta$ACC increases as KCR decreases, in line with noisier early neighborhoods when fewer categories are known (Sec.~\ref{sec:reliability}; Appendix~\ref{app:purity-known-unknown}). CLINC also benefits at each compared ratio, although its gains are not monotone in KCR.
On StackOverflow the gains are smaller and less monotone, consistent with more reliable local neighborhoods on this coarser topic-tag set.
At KCR$=$75\%, DiPo improves ACC over NCL by 3.05, 5.29, and 0.80 percentage points on BANKING, CLINC, and StackOverflow, respectively. Fig.~\ref{fig:banking-kcr05} shows the discovery curves on BANKING at KCR$=$5\%.

\subsection{LLM Anchor Selection}
\label{app:anchor-select}

Sec.~\ref{sec:llm-diverse} samples LLM-path anchors uniformly.
Prior LLM-assisted GCD methods often prefer uncertain instances instead~\citep{an-etal-2024-generalized,zou-etal-2026-active}.
We compare three rules under a matched budget \(\lvert\mathcal A\rvert=\lfloor\rho N\rfloor\), with all other DiPo settings fixed (expanded Top-$K$, random Top-$M$, mutual unqueried positives, three early rounds).
\emph{Random} draws anchors uniformly.
The two entropy rules score each training instance and retain the top-\(\lvert\mathcal A\rvert\) scores (ties broken by distance to the assigned cluster centroid).

\textbf{Neighbor-label entropy.}
Let \(\hat y_j\) be the current cluster pseudo-label of instance \(j\), and let \(\mathcal N_{k_{\mathrm{ent}}}(x_i)\) be the \(k_{\mathrm{ent}}\) nearest neighbors of \(x_i\) under the current embedding (excluding itself).
Define the empirical neighbor-label distribution
$$
\hat p_{ic}
=
\frac{1}{k_{\mathrm{ent}}}
\sum_{j\in\mathcal N_{k_{\mathrm{ent}}}(x_i)}
\mathbb{I}[\hat y_j=c],
$$
and the neighbor-label entropy
$$
H^{\mathrm{nbr}}_i
=
-\sum_{c=1}^{C}\hat p_{ic}\log\hat p_{ic}.
$$
Higher \(H^{\mathrm{nbr}}_i\) indicates that the local neighborhood spans more clusters.

\textbf{Soft-assignment entropy.}
Let \(\mathbf z_i\) be an L2-normalized embedding and \(\boldsymbol\mu_c\) the L2-normalized \(k\)-means centroids.
The soft assignment and its entropy are
$$
p_{ic}
=
\mathrm{softmax}_c\!\left(\mathbf z_i^\top\boldsymbol\mu_c/\tau\right),
\qquad
H^{\mathrm{soft}}_i
=
-\sum_{c=1}^{C}p_{ic}\log p_{ic},
$$
with temperature \(\tau{=}0.1\).
Higher \(H^{\mathrm{soft}}_i\) indicates a less peaked assignment over centroids.

\begin{table}[h]
\centering
\caption{LLM anchor selection at KCR$=$25\% (ACC/ARI/NMI, \%).
$^\dagger$Default. Best per column in \textbf{bold}.}
\label{tab:anchor-select}
\small
\setlength{\tabcolsep}{3.5pt}
\renewcommand{\arraystretch}{1.12}
\begin{tabular}{l ccc ccc}
\toprule
\multirow{2}{*}{\textbf{Anchor rule}}
& \multicolumn{3}{c}{\textbf{CLINC}}
& \multicolumn{3}{c}{\textbf{BANKING}} \\
\cmidrule(lr){2-4}\cmidrule(lr){5-7}
 & ACC & ARI & NMI & ACC & ARI & NMI \\
\midrule
Random$^\dagger$
& \textbf{93.69} & \textbf{89.57} & 96.80 & \textbf{79.38} & \textbf{69.53} & \textbf{87.29} \\
Soft-assignment entropy
& 93.38 & 89.03 & 96.66 & 79.25 & 68.89 & 86.75 \\
Neighbor-label entropy
& 93.56 & 89.40 & \textbf{96.81} & 78.12 & 67.87 & 86.42 \\
\bottomrule
\end{tabular}
\end{table}

Table~\ref{tab:anchor-select} shows that uniform sampling remains competitive with entropy-based alternatives under the same query budget.
On BANKING, soft-assignment entropy performs similarly to uniform sampling, while neighbor-label entropy yields lower scores; on CLINC, the three strategies produce similar results.
We therefore adopt uniform sampling for its simplicity and independence from clustering-based uncertainty estimates, rather than claiming a statistically significant advantage over alternative selection rules.

\subsection{Unqueried Positive Mining at Low KCR}
\label{app:mutual-lowkcr}

Table~\ref{tab:variant} compares unqueried positive mining at KCR$=$25\%.
Table~\ref{tab:mutual-lowkcr} repeats that comparison at KCR$=$10\% on BANKING and CLINC.
Only the positive for unqueried anchors changes.
Mutual is the nearest cluster-consistent mutual neighbor (Sec.~\ref{sec:mutual}).
Random draws from the same cluster-consistent pool without requiring the neighbor to retrieve the anchor in return.
The LLM path stays at its default.

On BANKING, mutual again outperforms random, and the margin is wider at KCR$=$10\% than at $25\%$ (Tables~\ref{tab:mutual-lowkcr} and~\ref{tab:variant}). Fewer known categories leave both the early representation and the cluster assignments on this path less reliable. A one-sided neighbor is then more often a false positive. Mutual retrieval keeps the pair only when both instances retrieve each other, so this constraint matters more when known-class supervision is scarce.

\begin{table}[t]
\centering
\caption{Ablation of unqueried positive mining at KCR$=$10\% on BANKING and CLINC. ACC, ARI, and NMI (\%).
Only the positive for unqueried anchors changes. The LLM path is fixed at its default.
Mutual is the nearest cluster-consistent mutual neighbor (Sec.~\ref{sec:mutual}); Random draws from the same cluster-consistent pool without mutual retrieval.
Best in bold.}
\label{tab:mutual-lowkcr}
\small
\setlength{\tabcolsep}{4pt}
\renewcommand{\arraystretch}{1.12}
\begin{tabular}{l ccc ccc}
\toprule
\multirow{2}{*}{\textbf{Unqueried positive}}
& \multicolumn{3}{c}{\textbf{CLINC}}
& \multicolumn{3}{c}{\textbf{BANKING}} \\
\cmidrule(lr){2-4}\cmidrule(lr){5-7}
 & ACC & ARI & NMI & ACC & ARI & NMI \\
\midrule
Random & 89.87 & 83.72 & 95.05 & 69.29 & 57.97 & 82.20 \\
Mutual & \textbf{92.62} & \textbf{88.05} & \textbf{96.45} & \textbf{74.25} & \textbf{64.72} & \textbf{85.20} \\
\bottomrule
\end{tabular}
\end{table}

\subsection{Encoded-Neighbor Pull by Rank}
\label{app:hardpos-grad}

The contrastive objective encodes one selected neighbor \(x_i^+\) as a second view (Sec.~\ref{sec:contrastive}).
For projected embeddings, let \(\pi_{i,+}\) be the temperature-scaled softmax mass on the encoded pair \((\mathbf z_i,\mathbf z_i^+)\), and let \(\mathcal P(i)\) be the SupCon positive set.
The InfoNCE pull weight of that pair is
\[
w_{i,+}=\bigl(1/|\mathcal P(i)|-\pi_{i,+}\bigr)_+,
\]
summed over both directions.
Near, already-aligned pairs have large \(\pi_{i,+}\) and therefore small \(w_{i,+}\).
Pull share is the fraction of \(\sum_i w_{i,+}\) that falls in a neighbor-rank bin.

\begin{figure*}[t]
\centering
\includegraphics[width=\linewidth]{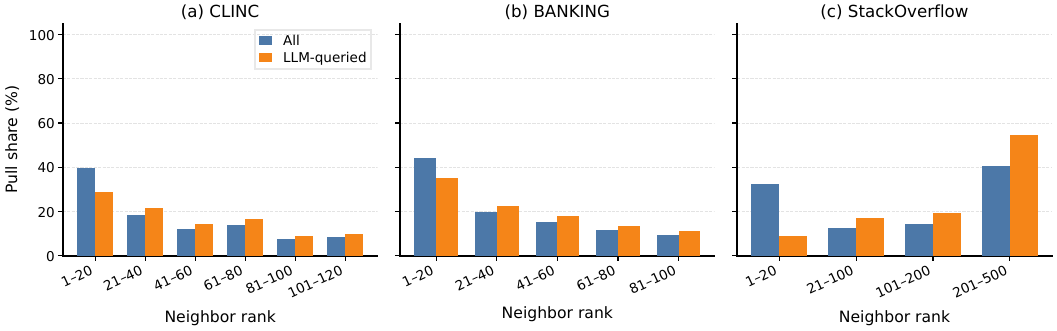}
\caption{\textbf{InfoNCE pull share by neighbor rank} (KCR$=$25\%).
(a)~CLINC. (b)~BANKING. (c)~StackOverflow.
Blue: all training anchors; orange: LLM-path anchors.
StackOverflow bins are merged for readability under \(K{=}500\).}
\label{fig:hardpos-pull-three}
\end{figure*}

We evaluate under default DiPo (random Top-\(M\) sampling on the LLM path; cluster-consistent mutual neighbors on the unqueried path; accumulated caches from epochs 0/5/10).
Fig.~\ref{fig:hardpos-pull-three} shows pull share by rank at KCR$=$25\% on CLINC, BANKING, and StackOverflow.
Table~\ref{tab:hardpos-grad} collapses ranks \(1\)--\(20\) versus \(>20\) at KCR$=$25\% and $50\%$, and splits the training set into All, the LLM path, and the unqueried path.

On the unqueried path, selected positives fall almost entirely in ranks \(1\)--\(20\) at both KCR settings, so far-rank pull comes from the LLM path.
On the full training set, neighbors beyond rank 20 are a minority of selected pairs, yet they carry most of the pull (Table~\ref{tab:hardpos-grad}; Fig.~\ref{fig:hardpos-pull-three}).
Within the LLM path the imbalance is sharper, especially on StackOverflow where \(K{=}500\) exposes a long tail.
The same pattern holds at KCR$=$50\% on CLINC and BANKING: unqueried positives remain local, while LLM-path neighbors beyond rank 20 again account for most of that subset's pull.
Less-local verified positives are therefore uncommon under DiPo, but they dominate the attractive term.

\begin{table}[t]
\centering
\caption{Share of encoded neighbors (\(x_i^+\)) versus InfoNCE pull.
All: full training set. LLM path / Unqueried path: anchors that do / do not receive LLM verification (Sec.~\ref{sec:llm-diverse}, Sec.~\ref{sec:mutual}).
Ranks \(1\)--\(20\) vs.\ \(>20\) use the current \(k\)NN ranking under each dataset's default \(K\).}
\label{tab:hardpos-grad}
\small
\setlength{\tabcolsep}{3.0pt}
\renewcommand{\arraystretch}{1.08}
\begin{tabular}{ll l cccc}
\toprule
\textbf{KCR} & \textbf{Dataset} & \textbf{Split}
& \textbf{Count \(1\)--\(20\)} & \textbf{Count \(>20\)}
& \textbf{Pull \(1\)--\(20\)} & \textbf{Pull \(>20\)} \\
\midrule
\multirow{9}{*}{25\%}
& \multirow{3}{*}{CLINC}
& All & 81.7 & 18.3 & 39.6 & 60.4 \\
& & LLM path & 32.1 & 67.9 & 28.7 & 71.3 \\
& & Unqueried path & 100.0 & 0.0 & 100.0 & 0.0 \\
\cmidrule(lr){2-7}
& \multirow{3}{*}{BANKING}
& All & 72.6 & 27.4 & 44.0 & 56.0 \\
& & LLM path & 43.8 & 56.2 & 35.2 & 64.8 \\
& & Unqueried path & 100.0 & 0.0 & 99.8 & 0.2 \\
\cmidrule(lr){2-7}
& \multirow{3}{*}{StackOverflow}
& All & 76.0 & 24.0 & 32.5 & 67.5 \\
& & LLM path & 10.8 & 89.2 & 9.0 & 91.0 \\
& & Unqueried path & 100.0 & 0.0 & 99.9 & 0.1 \\
\midrule
\multirow{6}{*}{50\%}
& \multirow{3}{*}{CLINC}
& All & 81.1 & 18.9 & 36.9 & 63.1 \\
& & LLM path & 29.3 & 70.7 & 25.5 & 74.5 \\
& & Unqueried path & 100.0 & 0.0 & 100.0 & 0.0 \\
\cmidrule(lr){2-7}
& \multirow{3}{*}{BANKING}
& All & 71.3 & 28.7 & 42.0 & 58.0 \\
& & LLM path & 40.4 & 59.6 & 32.8 & 67.2 \\
& & Unqueried path & 100.0 & 0.0 & 100.0 & 0.0 \\
\bottomrule
\end{tabular}
\end{table}

\subsection{Selected-Positive Accuracy}
\label{app:pos-acc}

Table~\ref{tab:pos-acc} reports the ground-truth accuracy of the neighbor \(x_i^+\) that enters the contrastive loss (Sec.~\ref{sec:contrastive}): the fraction of selected positives that share the anchor's category.
We use the same All / LLM path / Unqueried path split as Table~\ref{tab:hardpos-grad} under default DiPo at KCR$=$25\% (BANKING and CLINC with seed~$2$; StackOverflow with seed~$0$).

\begin{table}[h]
\centering
\caption{Selected-positive accuracy (\%, KCR$=$25\%).
All / LLM path / Unqueried path follow Table~\ref{tab:hardpos-grad}: full training set, anchors with LLM verification, and anchors without.
Accuracy is the fraction of selected neighbors that match the anchor's ground-truth category.}
\label{tab:pos-acc}
\small
\setlength{\tabcolsep}{4pt}
\renewcommand{\arraystretch}{1.12}
\begin{tabular}{lccc}
\toprule
\textbf{Dataset} & \textbf{All} & \textbf{LLM path} & \textbf{Unqueried path} \\
\midrule
BANKING & 86.0 & 81.4 & 90.3 \\
CLINC & 96.9 & 96.4 & 97.1 \\
StackOverflow & 87.8 & 86.9 & 88.1 \\
\bottomrule
\end{tabular}
\end{table}

Unqueried-path positives attain the highest accuracy on every dataset, consistent with mutual neighbors remaining local.
LLM-path accuracy is lower on BANKING than on CLINC or StackOverflow, as verified candidates span a wider range of ranks (Sec.~\ref{sec:diversity}; Fig.~\ref{fig:pos_mech}).
Sec.~\ref{sec:reliability} measured neighborhood purity on the pretrained encoder (Fig.~\ref{fig:purity}): at KCR$=$25\%, the nearest rank band already admits cross-class neighbors (same-class ratios $0.76$/$0.92$/$0.78$ on BANKING/CLINC/StackOverflow), and purity falls further in farther bins (mean $0.85$ nearest to $0.45$ farthest across settings).
Against that baseline, the selected positives in Table~\ref{tab:pos-acc} are more reliable on every dataset, including on the LLM path where candidates are drawn beyond the local neighborhood.
The two-path construction therefore supplies contrastive pairs that are more reliable than those obtained from representation-derived neighborhoods alone.
Pairwise LLM label quality on the candidate pool is reported separately in Appendix~\ref{app:llm-quality}.

\subsection{Number of LLM Annotation Rounds}
\label{app:llm-rounds}

DiPo queries the LLM only in early graph-refresh rounds and reuses the accumulated cache thereafter.
Table~\ref{tab:llm_rounds} varies the number of annotation rounds from 1 to 4 on BANKING at KCR$=$25\%, keeping all other hyperparameters at their defaults ($K{=}100$, $M{=}30$, $\rho{=}0.2$, random Top-$M$, mutual unqueried positives).
Rounds are synchronized with the refresh schedule: one round annotates at epoch 0 only; two rounds at epochs 0/5; the default three rounds at epochs 0/5/10; four rounds extend to epoch 15.

\begin{table}[h]
\centering
\caption{Effect of the number of LLM annotation rounds on BANKING (KCR$=$25\%). ACC, ARI, and NMI (\%). $^\dagger$Default.}
\label{tab:llm_rounds}
\small
\setlength{\tabcolsep}{4pt}
\renewcommand{\arraystretch}{1.15}
\begin{tabular}{cccc}
\toprule
\#Rounds & ACC & ARI & NMI \\
\midrule
1 & 74.12 & 63.50 & 84.43 \\
2 & 76.14 & 66.13 & 85.07 \\
3$^\dagger$ & 79.38 & 69.53 & 87.29 \\
4 & 79.68 & 69.51 & 86.83 \\
\bottomrule
\end{tabular}
\end{table}

A single early round already improves over neighborhood contrastive learning without LLM verification (Table~\ref{tab:ablation}), and adding a second and third round continues to raise ACC, ARI, and NMI as the cache accumulates verified same-class pairs.
A fourth round brings little further gain over the three-round default.
We therefore keep three annotation rounds as the default budget: most of the benefit is secured by epoch 10, and later refreshes reuse the cache without additional LLM queries.

\subsection{Result Stability}
\label{app:seeds}

Table~\ref{tab:main} reports DiPo as the mean over three seeds.
Table~\ref{tab:seeds} adds the corresponding standard deviations under the default configuration (random Top-$M$ sampling; mutual unqueried positives; Qwen3.5-Flash).
The standard deviations are small on all three datasets.

\begin{table}[h]
\centering
\caption{DiPo results (mean$\pm$std, \%) at KCR$=$25\% and $50\%$.}
\label{tab:seeds}
\small
\setlength{\tabcolsep}{3.5pt}
\renewcommand{\arraystretch}{1.15}
\begin{tabular}{llccc}
\toprule
Dataset & KCR & ACC & ARI & NMI \\
\midrule
\multirow{2}{*}{BANKING}
& 25\% & $79.02{\pm}1.07$ & $69.41{\pm}0.47$ & $86.92{\pm}0.33$ \\
& 50\% & $83.00{\pm}0.13$ & $73.36{\pm}0.56$ & $88.68{\pm}0.37$ \\
\midrule
\multirow{2}{*}{CLINC}
& 25\% & $93.57{\pm}0.11$ & $89.31{\pm}0.31$ & $96.75{\pm}0.10$ \\
& 50\% & $95.58{\pm}0.22$ & $92.26{\pm}0.71$ & $97.60{\pm}0.20$ \\
\midrule
\multirow{2}{*}{StackOverflow}
& 25\% & $87.00{\pm}0.85$ & $74.34{\pm}1.75$ & $81.90{\pm}0.57$ \\
& 50\% & $88.85{\pm}0.07$ & $78.11{\pm}0.23$ & $83.92{\pm}0.08$ \\
\bottomrule
\end{tabular}
\end{table}

\section{LLM Annotation}
\label{app:llm}

\subsection{Annotation Quality}
\label{app:llm-quality}

Table~\ref{tab:llm_quality_full} expands LLM relation metrics across five KCR settings (Qwen3.5-Flash).
BANKING has lower precision than CLINC and StackOverflow at every reported KCR, consistent with its fine-grained vertical domain.
At KCR$=$75\%, StackOverflow retains high precision and recall (0.91 and 0.94), while BANKING and CLINC have lower recall (0.79 and 0.74).
Despite the weaker BANKING labels, verify+expanded still yields the largest gains on that dataset in Table~\ref{tab:ablation}, so relational verification over an expanded pool remains useful even when the annotator is imperfect.

\begin{table}[h]
\centering
\caption{LLM pairwise label quality from the annotation caches (Qwen3.5-Flash).}
\label{tab:llm_quality_full}
\small
\setlength{\tabcolsep}{3.5pt}
\renewcommand{\arraystretch}{1.15}
\begin{tabular}{llcccc}
\toprule
Dataset & KCR & Precision & Recall & F1 & Accuracy \\
\midrule
\multirow{5}{*}{BANKING}
& 5\%  & 0.61 & 0.85 & 0.71 & 0.84 \\
& 10\% & 0.69 & 0.86 & 0.76 & 0.81 \\
& 25\% & 0.74 & 0.81 & 0.77 & 0.78 \\
& 50\% & 0.79 & 0.80 & 0.79 & 0.75 \\
& 75\% & 0.80 & 0.79 & 0.79 & 0.72 \\
\midrule
\multirow{5}{*}{CLINC}
& 5\%  & 0.84 & 0.84 & 0.84 & 0.92 \\
& 10\% & 0.95 & 0.85 & 0.90 & 0.89 \\
& 25\% & 0.96 & 0.81 & 0.88 & 0.85 \\
& 50\% & 0.97 & 0.79 & 0.87 & 0.83 \\
& 75\% & 0.85 & 0.74 & 0.79 & 0.83 \\
\midrule
\multirow{5}{*}{StackOverflow}
& 5\%  & 0.87 & 0.81 & 0.84 & 0.97 \\
& 10\% & 0.86 & 0.83 & 0.85 & 0.90 \\
& 25\% & 0.95 & 0.90 & 0.92 & 0.90 \\
& 50\% & 0.95 & 0.84 & 0.89 & 0.84 \\
& 75\% & 0.91 & 0.94 & 0.92 & 0.87 \\
\bottomrule
\end{tabular}
\end{table}

\subsection{Annotation Quality under Different Top-$M$ Sampling}
\label{app:llm-topm}

Complementing Table~\ref{tab:llm_quality_full}, we hold the annotation budget fixed at KCR$=$25\% ($M{=}30$, same $\rho$ and Top-$K$ as the main experiments) and vary only how the $M$ candidates are drawn from each anchor's Top-$K$ neighborhood: Front (nearest third), Random (uniform), and Rear (farthest third).
Metrics are scored against ground-truth same-class equality (Table~\ref{tab:llm_quality_topm}).

\begin{table}[h]
\centering
\caption{LLM pairwise label quality under Front / Random / Rear Top-$M$ sampling (KCR$=$25\%, Qwen3.5-Flash).}
\label{tab:llm_quality_topm}
\small
\setlength{\tabcolsep}{3.5pt}
\renewcommand{\arraystretch}{1.15}
\begin{tabular}{llcccc}
\toprule
Dataset & Sampling & Precision & Recall & F1 & Accuracy \\
\midrule
\multirow{3}{*}{BANKING}
& Front  & 0.84 & 0.85 & 0.84 & 0.79 \\
& Random & 0.74 & 0.81 & 0.77 & 0.78 \\
& Rear   & 0.59 & 0.80 & 0.68 & 0.76 \\
\midrule
\multirow{3}{*}{CLINC}
& Front  & 0.97 & 0.81 & 0.88 & 0.82 \\
& Random & 0.96 & 0.81 & 0.88 & 0.85 \\
& Rear   & 0.91 & 0.81 & 0.85 & 0.88 \\
\midrule
\multirow{3}{*}{StackOverflow}
& Front  & 0.96 & 0.87 & 0.91 & 0.87 \\
& Random & 0.95 & 0.90 & 0.92 & 0.90 \\
& Rear   & 0.94 & 0.91 & 0.93 & 0.90 \\
\bottomrule
\end{tabular}
\end{table}

Sampling changes the difficulty of the queried pairs rather than the LLM itself.
Front concentrates verification on the nearest neighbors and therefore yields the highest precision on every dataset, most sharply on BANKING.
Recall is comparatively stable across policies, so the F1 gap largely tracks precision.
On CLINC and StackOverflow, absolute quality remains high under all three strategies, and pairwise accuracy even increases from Front to Rear as the sampled set includes more true negatives among far neighbors.
Thus far-neighbor verification is hardest on BANKING, while CLINC and StackOverflow remain comparatively reliable away from the local band.

These quality trends should not be read as a preference for Front sampling in discovery.
The candidate-sampling block in Table~\ref{tab:variant} shows Front to be the weakest Top-$M$ rule despite its higher pairwise precision, consistent with the oracle sampling study in Sec.~\ref{sec:diversity}: useful same-class relations are not concentrated among the nearest neighbors.
Random sits between Front and Rear in annotation difficulty and is the default DiPo policy under a fixed budget $M$.

\subsection{Different LLM Annotators}
\label{app:llm-variants}

Table~\ref{tab:llm_variants} compares three compact annotators on BANKING at KCR$=$25\% under the default DiPo configuration ($K{=}100$, $M{=}30$, $\rho{=}0.2$, random Top-$M$, mutual unqueried positives).
We report pairwise label quality and discovery ACC/ARI/NMI.
Qwen3.5-Flash is the default used in the main experiments.

\begin{table}[h]
\centering
\caption{LLM annotator comparison on BANKING (KCR$=$25\%). Pairwise metrics and discovery ACC/ARI/NMI (\%). $^\dagger$Default annotator.}
\label{tab:llm_variants}
\small
\setlength{\tabcolsep}{3.2pt}
\renewcommand{\arraystretch}{1.15}
\begin{tabular}{lcccc ccc}
\toprule
\multirow{2}{*}{LLM} & \multicolumn{4}{c}{Pairwise quality} & \multicolumn{3}{c}{Discovery} \\
\cmidrule(lr){2-5}\cmidrule(lr){6-8}
 & Prec. & Rec. & F1 & Acc. & ACC & ARI & NMI \\
\midrule
Qwen3.5-Flash$^\dagger$ & 0.74 & 0.81 & 0.77 & 0.78 & 79.38 & 69.53 & 87.29 \\
Qwen3.8-Flash & 0.79 & 0.67 & 0.73 & 0.76 & 78.31 & 68.88 & 86.70 \\
Doubao-Seed-2.0-mini & 0.65 & 0.58 & 0.62 & 0.83 & 78.18 & 67.83 & 86.51 \\
\bottomrule
\end{tabular}
\end{table}

Under the same query schedule, Qwen3.8-Flash raises precision and lowers recall relative to Qwen3.5-Flash, while Doubao-Seed-2.0-mini is weaker on precision, recall, and F1.
Discovery ACC/ARI/NMI nevertheless stay close across all three annotators.
The comparison covers two Qwen variants and one Doubao model; it does not exhaust the Flash-tier API space.

\subsection{Cache Reuse under Early Annotation}
\label{app:llm-reuse}

DiPo queries the LLM only in the first three graph-refresh rounds (epochs 0, 5, and 10) and then reuses the accumulated cache (Sec.~\ref{sec:llm-diverse}).
Table~\ref{tab:llm_reuse} reports reuse diagnostics at KCR$=$25\% under the default main-result configuration.
\emph{Cached anchors} counts training instances with at least one cached same-or-different label after that epoch.
\emph{Pair hit} is the fraction of the current Top-$M$ query pairs that are already in the cache.
\emph{Survive-1} is the fraction of historically verified same-class pairs that still appear in the anchor's current Top-$K$; LLM-path positives are sampled from this intersection.
\emph{Empty} is the fraction of cached anchors for which that intersection is empty; those anchors use the Top-$K$ fallback in Sec.~\ref{sec:llm-diverse}.

\begin{table}[t]
\centering
\caption{LLM cache reuse under default DiPo (KCR$=$25\%).
Annotation runs at epochs 0/5/10; later epochs reuse the cache only.
Cached anc.: cumulative anchors with cached labels.
Pair hit: fraction of current Top-$M$ query pairs already cached.
Survive-1: fraction of cached same-class pairs still in the current Top-$K$.
Empty: fraction of cached anchors with no surviving same-class neighbor in Top-$K$.}
\label{tab:llm_reuse}
\small
\setlength{\tabcolsep}{3.5pt}
\renewcommand{\arraystretch}{1.12}
\begin{tabular}{ll cccc}
\toprule
Dataset & Epoch & Cached anc. & Pair hit & Survive-1 & Empty \\
\midrule
\multirow{4}{*}{CLINC}
& 0 (round 1) & 1{,}800 & 0.00 & 1.00 & 0.01 \\
& 5 (round 2) & 3{,}407 & 0.03 & 0.98 & 0.01 \\
& 10 (round 3) & 4{,}860 & 0.05 & 0.98 & 0.01 \\
& 35 (reuse) & 4{,}860 & 0.06 & 0.97 & 0.01 \\
\midrule
\multirow{4}{*}{BANKING}
& 0 (round 1) & 1{,}800 & 0.00 & 1.00 & 0.01 \\
& 5 (round 2) & 3{,}241 & 0.05 & 0.93 & 0.01 \\
& 10 (round 3) & 4{,}403 & 0.09 & 0.92 & 0.01 \\
& 35 (reuse) & 4{,}403 & 0.11 & 0.84 & 0.01 \\
\midrule
\multirow{4}{*}{StackOverflow}
& 0 (round 1) & 1{,}798 & 0.00 & 1.00 & 0.08 \\
& 5 (round 2) & 3{,}397 & 0.00 & 0.95 & 0.08 \\
& 10 (round 3) & 4{,}844 & 0.01 & 0.93 & 0.07 \\
& 35 (reuse) & 4{,}844 & 0.01 & 0.82 & 0.07 \\
\bottomrule
\end{tabular}
\end{table}

After round 3 the cache size freezes on every dataset, and the unique-anchor count stays well below $3{\times}\rho N$ because later random draws overlap earlier ones.
API calls therefore stop while training continues.

Survive-1 and Pair hit answer different questions (Table~\ref{tab:llm_reuse}).
On CLINC, Survive-1 stays high through mid-training, so verified same-class pairs remain available inside the refreshed Top-$K$ without new queries.
BANKING shows a larger Survive-1 drop by epoch 35 (0.84), while Pair hit remains modest (0.11), consistent with greater neighborhood churn on this fine-grained domain.
Pair hit at the same snapshots remains low on all three datasets: few of the \emph{current} Top-$M$ candidates were labeled in the early rounds.
The neighborhood is therefore moving, yet early same-class labels remain usable.
StackOverflow shows the same pattern under a larger pool ($K{=}500$), with a larger Survive-1 drop by mid-training, consistent with greater rank churn.
Even there, most verified same-class pairs survive, and Pair hit stays near zero.
Empty pools remain rare on CLINC and BANKING (about 1\% of cached anchors).
On StackOverflow the empty rate is higher (7--8\%), in line with coarser categories and a larger Top-$K$, but the majority of cached anchors still retain at least one verified same-class neighbor.
Thus early annotation with cache reuse continues to supply LLM-path positives after the neighborhood refreshes; it does not imply that a live Top-$M$ query would mostly repeat already labeled pairs.

\subsection{Annotation Cost}
\label{app:llm-cost}

\begin{table}[h]
\centering
\caption{LLM annotation budget under Qwen3.5-Flash (three early rounds). Input/output tokens are reconstructed from the saved prompts and responses with a Qwen tokenizer. Costs are estimated in USD.}
\label{tab:cost}
\small
\setlength{\tabcolsep}{3.5pt}
\renewcommand{\arraystretch}{1.15}
\begin{tabular}{lrrr}
\toprule
Dataset & Input tok. & Output tok. & Cost (\$) \\
\midrule
BANKING & 5{,}428{,}714 & 405{,}775 & 0.30 \\
CLINC & 5{,}019{,}416 & 447{,}846 & 0.30 \\
StackOverflow & 5{,}454{,}988 & 540{,}939 & 0.55 \\
\bottomrule
\end{tabular}
\end{table}
Table~\ref{tab:cost} reports absolute token usage and estimated USD cost for the three early annotation rounds under the default DiPo schedule.

\subsection{Prompt Templates}
\label{app:llm-prompt}
\label{app:prompt}

Each queried anchor is sent in one LLM call with $M$ numbered neighbors.
The model returns JSON of the form
\begin{verbatim}
{"anchor_index": <id>, "same": [<neighbor_ids>...]}
\end{verbatim}
listing 1-based indices of neighbors judged as the same category; unlisted neighbors are treated as different.
No category names are provided.
The three datasets share this protocol and differ mainly in the same-category criterion:

\begin{center}
\small
\begin{tabular}{lll}
\toprule
Dataset & Criterion & Same iff \\
\midrule
BANKING & banking \emph{action} & same requested system action \\
CLINC & user \emph{goal} & same assistant goal \\
StackOverflow & primary \emph{platform} & same tech./product ecosystem \\
\bottomrule
\end{tabular}
\end{center}
\vspace{0.25em}
\noindent
The BANKING system prompt is given below.
CLINC and StackOverflow keep the same output format and decision rules, substituting the criterion in the table (with dataset-specific examples) for the BANKING action rule.
{\footnotesize
\begin{verbatim}
You are a banking intent classification assistant. Your task is to determine
whether the anchor query and its candidate neighbors belong to the same
intent category.

Before judging each anchor-neighbor pair, first read all candidate neighbors
as a whole to understand the surrounding context, rather than evaluating each
neighbor in isolation.

Judge by the requested action, not by surface form.
- SAME intent: the two utterances ask the system to perform the same banking
  action, even if wording, entities, amounts, or account details differ
  (e.g., "what's my balance" vs "how much money is in my checking account").
- DIFFERENT intent: the requested actions differ, even when keywords overlap
  (e.g., "transfer money" vs "check transfer status"; "activate card" vs
  "report lost card").

Surface similarity is evidence, not proof: shared wording does not make two
utterances the same intent, and different wording does not make them different.

**Output Format**: Output a valid JSON object with the following structure:
{"anchor_index": <index>, "same": [<neighbor_number>, ...]}
- List ONLY the neighbor numbers (1-based, as shown in the neighbor list)
  that share the SAME intent as the anchor.
- Neighbors not listed are treated as DIFFERENT intent.
- If none share the same intent, output an empty list: "same": []

Example: if neighbors 2 and 5 match the anchor, output
{"anchor_index": 123, "same": [2, 5]}

IMPORTANT:
1. Neighbor numbers MUST be integers from 1..num_neighbors.
2. Include a neighbor only when confident; omit borderline pairs.
   A wrong match costs more than a missed one.
3. Clear paraphrases are confident matches.
4. Keyword overlap alone is never enough.
5. Judge each neighbor independently; the number of matches is not fixed.
\end{verbatim}
}

\subsection{Sensitivity to Prompt Specificity}
\label{app:prompt-sensitivity}

We compare three prompt variants at KCR$=$25\%.
\emph{Original} uses dataset-specific criteria, domain examples, and
detailed decision rules. \emph{Task-defined} uses shorter instructions
without domain examples, retaining a brief category definition:
match the user goal or issue for BANKING and CLINC, and the primary
technology or platform for StackOverflow. \emph{Generic} uses
identical instructions across all three datasets, without domain
examples or a task-specific category definition. All variants ask
which numbered neighbors share the anchor's category.

\paragraph{Task-defined prompts.}
The system prompts use the template below. Replacing
\texttt{\{criterion\}} with the corresponding text gives the
complete prompt, with line breaks adjusted here for readability.
The user message supplies the anchor and its numbered neighbors.

{\small
\begin{verbatim}
For each numbered neighbor, decide whether it belongs to the same category
as the anchor. {criterion} Different wording or incidental details can still
belong to the same category. A broad connection alone is insufficient.
\end{verbatim}
}

\noindent\textbf{BANKING and CLINC (\texttt{\{criterion\}}).}

{\small
\begin{verbatim}
Match the specific user goal or issue. Differences in the requested action,
relevant object, or reported state matter when they change what the user needs.
\end{verbatim}
}

\noindent\textbf{StackOverflow (\texttt{\{criterion\}}).}

{\small
\begin{verbatim}
Match the primary technology, platform, or product ecosystem the question is
about. Different tasks within the same primary technology can match. A tool 
mentioned only in passing does not establish a match.
\end{verbatim}
}

\paragraph{Generic prompt.}
The same system prompt is used across all three datasets, without
dataset-specific criteria or domain examples. The user message
supplies the anchor and its numbered neighbors.

{\small
\begin{verbatim}
For each numbered neighbor, decide whether it belongs to the same category
as the anchor. Use a consistent level of detail across the comparisons.
Different wording or incidental details can still belong to the same category.
A broad connection alone is insufficient.
\end{verbatim}
}

\begin{table}[t]
\centering
\caption{Discovery performance under three prompt variants at
KCR$=$25\% (ACC/ARI/NMI, \%).}
\label{tab:prompt-sensitivity}
\small
\setlength{\tabcolsep}{3pt}
\renewcommand{\arraystretch}{1.12}
\begin{tabular}{l ccc ccc ccc}
\toprule
\multirow{2}{*}{\textbf{Prompt}}
& \multicolumn{3}{c}{\textbf{CLINC}}
& \multicolumn{3}{c}{\textbf{BANKING}}
& \multicolumn{3}{c}{\textbf{StackOverflow}} \\
\cmidrule(lr){2-4}\cmidrule(lr){5-7}\cmidrule(lr){8-10}
& ACC & ARI & NMI & ACC & ARI & NMI & ACC & ARI & NMI \\
\midrule
Original
& 93.69 & 89.57 & 96.80
& 79.38 & 69.53 & 87.29
& 87.60 & 75.58 & 82.30 \\
Task-defined
& 92.80 & 88.21 & 96.31
& 77.86 & 68.54 & 86.67
& 86.20 & 73.04 & 80.99 \\
Generic
& 92.22 & 86.83 & 95.96
& 78.21 & 68.28 & 86.66
& 84.90 & 69.82 & 80.10 \\
\bottomrule
\end{tabular}
\end{table}

\begin{table}[t]
\centering
\caption{LLM pairwise annotation quality for the three prompt
variants at KCR$=$25\%. Precision, recall, and F1 treat
same-category pairs as positives. Original results are reproduced
from Table~\ref{tab:llm_quality_full}.}
\label{tab:prompt-annotation}
\small
\setlength{\tabcolsep}{5pt}
\renewcommand{\arraystretch}{1.1}
\begin{tabular}{llcccc}
\toprule
Dataset & Prompt & Precision & Recall & F1 & Accuracy \\
\midrule
\multirow{3}{*}{BANKING}
& Original     & 0.74 & 0.81 & 0.77 & 0.78 \\
& Task-defined & 0.71 & 0.83 & 0.76 & 0.76 \\
& Generic      & 0.75 & 0.74 & 0.74 & 0.75 \\
\midrule
\multirow{3}{*}{CLINC}
& Original     & 0.96 & 0.81 & 0.88 & 0.85 \\
& Task-defined & 0.93 & 0.83 & 0.88 & 0.85 \\
& Generic      & 0.96 & 0.77 & 0.85 & 0.83 \\
\midrule
\multirow{3}{*}{StackOverflow}
& Original     & 0.95 & 0.90 & 0.92 & 0.90 \\
& Task-defined & 0.92 & 0.91 & 0.91 & 0.87 \\
& Generic      & 0.87 & 0.12 & 0.21 & 0.32 \\
\bottomrule
\end{tabular}
\end{table}

The original prompts give the highest scores across datasets,
while the task-defined variants retain most of their performance
(Table~\ref{tab:prompt-sensitivity}). Relative to the original
prompts, the generic prompt reduces ACC by 1.17, 1.47, and
2.70 points on BANKING, CLINC, and StackOverflow, respectively,
with the largest decline on StackOverflow. Its categories are
relatively few and group questions by primary technology or
platform, so questions about quite different tasks can still
share a category. Without this criterion, the generic prompt
may miss valid positives across tasks within a platform:
its same-category recall on StackOverflow is only 12.16\%
(Table~\ref{tab:prompt-annotation}). The task-defined prompt
raises recall to 90.72\%, with 91.72\% precision. This contrast
offers one possible explanation for the performance drop under
the generic prompt. With the task-defined prompt, StackOverflow
reaches 86.20\% ACC, 1.40 points below the original.

\subsection{Case Study of LLM Pairwise Intent Labeling on BANKING}
\label{app:llm-labeling-cases}
BANKING is a fine-grained vertical-domain benchmark: many of its 77 intents share near-identical lexical templates and differ only by a subtle functional cue (e.g., use vs.\ hold a currency, fee vs.\ limit, order vs.\ link a card).
We therefore use it to inspect LLM pairwise same-or-different judgments qualitatively.
False positives typically arise when surface-similar queries belong to distinct intents; false negatives arise when same-intent paraphrases omit a cue the LLM overweights (e.g., ``specific date'', mention of ``card''); correct hard negatives usually hinge on catching that single cue.
Notation: A denotes the anchor. FP, FN, and TN denote cases where a gold label of different is predicted as same ($0{\to}1$), a gold label of same is predicted as different ($1{\to}0$), and a gold label of different is predicted as different ($0{\to}0$), where $1$ means same-class.

\paragraph{Failure modes.}
{\small
\setlength{\tabcolsep}{3pt}
\noindent\textit{Currency / payment-method.}\\
\begin{tabular}{@{}p{0.72cm}p{\dimexpr\linewidth-0.95cm\relax}@{}}
A & ``what currencies can i use?'' (\texttt{supported\_cards\_and\_currencies}) \\
FP & ``which flat currencies can i use from you?'' (\texttt{fiat\_currency\_support}) \\
FP & ``what currencies can i use to top up my account?'' (\texttt{transfer\_into\_account}) \\
FN & ``what card or currency can i use to pay?'' (\texttt{supported\_cards\_and\_currencies}) \\
\end{tabular}

\smallskip
\noindent\textit{Card delivery schedule vs.\ delayed arrival.}\\
\begin{tabular}{@{}p{0.72cm}p{\dimexpr\linewidth-0.95cm\relax}@{}}
A & ``can cards be dispatched on a specific date?'' (\texttt{card\_delivery\_estimate}) \\
FN & ``how soon do cards arrive after i order them?'' (\texttt{card\_delivery\_estimate}) \\
FN & ``when will i receive the card?'' (\texttt{card\_delivery\_estimate}) \\
A & ``i am still waiting for my card.'' (\texttt{card\_arrival}) \\
FP & ``how long until the card arrives?'' (\texttt{card\_delivery\_estimate}) \\
\end{tabular}

\smallskip
\noindent\textit{Declined transfer vs.\ declined card payment.}\\
\begin{tabular}{@{}p{0.72cm}p{\dimexpr\linewidth-0.95cm\relax}@{}}
A & ``\ldots{} my credit keeps being declined \ldots{} what is the status of my card?'' (\texttt{declined\_transfer}) \\
FP & ``today i was out eating and my card was declined. why's that?'' (\texttt{card\_not\_working}) \\
FP & ``why has my card been declined? whats the deal?'' (\texttt{declined\_card\_payment}) \\
\end{tabular}

\smallskip
\noindent\textit{Top-up fee channel / status.}\\
\begin{tabular}{@{}p{0.72cm}p{\dimexpr\linewidth-0.95cm\relax}@{}}
A & ``what are the top-up fees for my card?'' (\texttt{top\_up\_by\_card\_charge}) \\
FP & ``what is the fee to top-up my account'' (\texttt{top\_up\_by\_bank\_transfer\_charge}) \\
FN & ``will i be charged a fee for topping up using a european card?'' (\texttt{top\_up\_by\_card\_charge}) \\
A & ``i am unable to use my top-up on the app. could you explain this to me?'' (\texttt{top\_up\_reverted}) \\
FP & ``i tried to top-up, why didn't it work?'' (\texttt{top\_up\_failed}) \\
FP & ``is my top up not working?'' (\texttt{pending\_top\_up}) \\
\end{tabular}
}

\paragraph{Hard negatives labeled correctly.}
{\small
\setlength{\tabcolsep}{3pt}
\noindent\textit{Use vs.\ hold / exchange.}\\
\begin{tabular}{@{}p{0.72cm}p{\dimexpr\linewidth-0.95cm\relax}@{}}
A & ``what currencies can i use?'' (\texttt{supported\_cards\_and\_currencies}) \\
TN & ``what currencies can i hold?'' (\texttt{fiat\_currency\_support}) \\
TN & ``what different currencies can i get?'' (\texttt{exchange\_via\_app}) \\
\end{tabular}

\smallskip
\noindent\textit{Fee vs.\ limit / payment fee.}\\
\begin{tabular}{@{}p{0.72cm}p{\dimexpr\linewidth-0.95cm\relax}@{}}
A & ``what are the top-up fees for my card?'' (\texttt{top\_up\_by\_card\_charge}) \\
TN & ``what is the top-up limit for my card?'' (\texttt{top\_up\_limits}) \\
TN & ``is there a fee for paying by card?'' (\texttt{card\_payment\_fee\_charged}) \\
\end{tabular}

\smallskip
\noindent\textit{Order vs.\ link a card.}\\
\begin{tabular}{@{}p{0.72cm}p{\dimexpr\linewidth-0.95cm\relax}@{}}
A & ``where do i order a card?'' (\texttt{order\_physical\_card}) \\
TN & ``how do i add a new card?'' (\texttt{card\_linking}) \\
A & ``how do i link a new payment card?'' (\texttt{card\_linking}) \\
TN & ``how do i order a card?'' (\texttt{order\_physical\_card}) \\
\end{tabular}

\smallskip
\noindent\textit{ATM vs.\ acceptance; delivery vs.\ related card intents.}\\
\begin{tabular}{@{}p{0.72cm}p{\dimexpr\linewidth-0.95cm\relax}@{}}
A & ``where can i find mastercard atms?'' (\texttt{atm\_support}) \\
TN & ``where can i use my mastercard?'' (\texttt{card\_acceptance}) \\
A & ``can cards be dispatched on a specific date?'' (\texttt{card\_delivery\_estimate}) \\
TN & ``when will my new card be delivered?'' (\texttt{card\_arrival}) \\
TN & ``are cards available to those outside of the uk?'' (\texttt{country\_support}) \\
\end{tabular}
}

\noindent
Overall, LLM pairwise judgments are informative but brittle on BANKING: the model often catches the key functional cue, yet still confuses near-template neighbors when that cue is weak or omitted.

\section{Limitations}
\label{app:limitations}

\textbf{LLM labeling errors.}
DiPo uses the LLM for same-or-different verification only.
Pairwise quality is high on CLINC and StackOverflow, but lower on BANKING under the default random Top-$M$ policy (Table~\ref{tab:llm_quality}), where near-template intents are often confused (Appendix~\ref{app:llm-labeling-cases}).
False positives that pass verification can still enter the contrastive loss.
A conservative prompt and a partial query budget reduce this exposure, but they do not remove annotator error on fine-grained vertical domains.

\textbf{API-based annotation.}
All main results use Qwen3.5-Flash under a fixed early-round budget.
A matched Qwen3.8-Flash run and a Doubao-Seed-2.0-mini run on BANKING remain close in discovery scores (Appendix~\ref{app:llm-variants}), but the comparison is still limited in provider coverage.
The method therefore assumes API access in the first few discovery refreshes.
We have not tested a distilled local judge or fully offline annotation.
Caching keeps the cost modest on our benchmarks (Appendix~\ref{app:llm-cost}), but larger or repeatedly refreshed corpora would still need a budgeted schedule.

\textbf{Static early cache.}
LLM queries run only in the first three graph-refresh rounds; later epochs reuse the accumulated cache.
Under this schedule, early verified pairs largely remain inside the refreshed Top-$K$, while few of the current Top-$M$ candidates were labeled in those rounds (Appendix~\ref{app:llm-reuse}).
The cache is not recomputed as the neighborhood continues to move, so stale pairs may linger and newly informative far neighbors that appear late are never verified.
Selective late refresh under a fixed budget is not studied here.

\textbf{Unqueried path and initialization.}
Most anchors never receive an LLM judgment.
Their positives are nearest cluster-consistent mutual neighbors, so errors in early clustering or in the pretrained encoder can still propagate on that path, especially at low known-category ratios (Appendix~\ref{app:mutual-lowkcr}).
DiPo also follows the standard two-stage text GCD pipeline with a fixed BERT backbone.
Other encoders and end-to-end training without that initialization are untested.

\textbf{Evaluation scope.}
Experiments cover English short-utterance and title GCD on BANKING, CLINC, and StackOverflow, with a fixed BERT encoder and with the ground-truth category count \(C\) given to test-time \(k\)-means.
Transfer to non-English data, long documents, unknown cardinality, or other modalities is not evaluated.
The prompts further encode dataset-specific same-category criteria (Appendix~\ref{app:prompt}), which are task priors rather than universal semantic boundaries.
The main comparison in Table~\ref{tab:main} reports DiPo's mean performance over three random seeds, with standard deviations in Appendix~\ref{app:seeds}; ablation experiments report single-seed results.

\end{document}